\documentclass[lettersize,journal]{IEEEtran}

\usepackage[T1]{fontenc}
\usepackage{amsmath}
\usepackage{amssymb}
\usepackage{amsfonts}
\usepackage{bm}

\usepackage[ruled,vlined,linesnumbered]{algorithm2e}

\usepackage{graphicx}
\usepackage{array}
\usepackage{booktabs}
\usepackage{multirow}

\usepackage[
    caption=false,       
    font=normalsize,     
    labelfont=rm,        
    textfont=rm          
]{subfig}

\usepackage{textcomp}
\usepackage{stfloats}
\usepackage{placeins}
\usepackage{url}
\usepackage[noadjust]{cite}
\usepackage{xcolor}

\graphicspath{{figures/}}

\let\OriginalCite\cite
\renewcommand{\cite}[1]{\textcolor{black}{\OriginalCite{#1}}}
\let\OriginalRef\ref
\renewcommand{\ref}[1]{\textcolor{black}{\OriginalRef{#1}}}
\begin{document}

\title{An Intention and Interaction-Driven Fast-Slow
Decision-Making System for Autonomous Driving Under Human Uncertainty}

\author{Hai Lin, {Shiyu Fang, Jiarui Zhang, Zhoudong Yan, Yiming Cui, Peng Hang, and Jian Sun}%
\thanks{{This work was supported in part by the Interdisciplinary Disciplines Breakthrough Plan of the Ministry of Education of China (No.~JYB2025XDXM123) and the National Natural Science Foundation of China (52125208, 52302502).}}%
\thanks{{S.~Fang, J.~Zhang, P.~Hang and J.~Sun are with the Key Laboratory of Road and Traffic Engineering of the State, Ministry of Education, Tongji University, Shanghai 201804, China. (e-mail: linhai0819@tongji.edu.cn; fangshiyu@tongji.edu.cn;
zjr0915@tongji.edu.cn; yanzd@tongji.edu.cn; yim211@tongji.edu.cn; hangpeng@tongji.edu.cn;
sunjian@tongji.edu.cn)}}%
\thanks{{Corresponding author: Shiyu Fang}}}

\maketitle

\begin{abstract}
As autonomous driving technology matures and enters commercial deployment, expectations of autonomous vehicles are expanding beyond safe point-to-point transportation to include responsiveness to passengers' personalized needs. However, accommodating passenger preferences while maintaining appropriate interactions with other road users remains a challenge, highlighting the need to integrate intention-driven and interaction-driven decision-making. To address this challenge, this paper proposes an intent-conditioned fast--slow decision-making framework that integrates large language model (LLM) reasoning with Bayesian games to unify intention understanding and interactive decision-making. The slow system processes scene information, motion histories, and passenger instructions, mapping passenger preferences and surrounding-vehicle intentions to driving-style parameters and probability distributions over behavioral types. Conditioned on these outputs, the fast system jointly optimizes lateral maneuvers and longitudinal acceleration under safety and motion constraints. Intention-inference evaluations, multi-scenario comparative and ablation studies, and passenger-instruction response experiments demonstrate that the proposed framework improves task success and traffic efficiency while maintaining safety and ride comfort, and adapts driving strategies to changing passenger requests and surrounding-vehicle behavior. The effectiveness of the system is confirmed in field interactions in Tongji Smart Town.  The code is publicly available at 
\url{https://github.com/RedwhiskeredBulbul/llmgame}.
\end{abstract}


\section{Introduction}
\label{sec:introduction}

\IEEEPARstart{R}{ecent} advances in autonomous driving have substantially improved road safety, traffic efficiency, and mobility services~\cite{chen2023milestones,paden2016survey,schwarting2018planning}. As driving automation advances to higher levels, the human role gradually shifts from active driver to passenger, requiring autonomous vehicles not only to execute driving tasks safely but also to understand the intent-based driving-behavior requirements conveyed in passengers' natural-language requests and adapt their behavior accordingly~\cite{cui2024driveasspeak}. A central challenge is that the autonomous driving behavior be understandable  and safe to other traffic participants.The passenger requests can not push the autonomous driving behavior beyond reasonable bound. Achieving this balance requires the decision-making system to couple interaction-driven decision-making with intention-driven decision-making.

Autonomous-driving decision-making requires both interaction with other road users and an understanding of the intentions underlying driving behavior. Existing approaches broadly include rule-based, learning-based, and game-theoretic methods. Rule-based methods explicitly encode behavioral logic and safety conditions, as exemplified by formal safety frameworks such as Responsibility-Sensitive Safety (RSS)~\cite{shalev2017formal}, but their adaptability depends on predefined rules and assumptions. Learning-based methods, particularly deep reinforcement learning, acquire flexible driving policies through interaction with the environment~\cite{kendall2019learning}, although generalization and interpretability remain challenges. Moreover, prediction--planning pipelines that treat surrounding-vehicle trajectories as fixed inputs may inadequately capture how ego-vehicle actions influence others' responses~\cite{schwarting2019social,sadigh2016planning}. These limitations motivate interaction-driven decision-making that explicitly accounts for the mutual influence among traffic participants. Game theory provides a principled foundation for interaction-driven decision-making by jointly modeling ego-vehicle strategies and surrounding-vehicle responses. Noncooperative and leader--follower games capture strategic dependencies in interactive driving~\cite{hang2021human}, while social value orientation accounts for heterogeneous preferences~\cite{schwarting2019social}. Bayesian games further incorporate uncertainty over behavioral types into decision-making and trajectory planning~\cite{huang2024bayesian}. Efficient dynamic-game solvers, learned behavioral priors, and scalable planning under intentional uncertainty extend the capabilities of this framework~\cite{fridovich2020ilqgames,lidard2024blending,huang2026fast}. These advances strengthen the ability to anticipate how surrounding vehicles respond to ego-vehicle actions. Nevertheless, game-theoretic decisions depend on utility parameters and behavioral beliefs. Generating personalized driving behavior based on passenger requests and observed driving behavior remains challenging, limiting the effective integration of intention understanding with interaction-driven decision-making.

Intention-driven decision-making addresses a complementary requirement: understanding passengers' goals and surrounding drivers' intentions, and using this understanding to guide driving behavior. Large language models (LLMs) offer a promising foundation through their natural-language understanding, contextual knowledge, and reasoning capabilities~\cite{yang2023llm4drive,fang2025codrivingllm,fang2025corevla}. Semantic reasoning approaches, represented by Drive Like a Human and DiLu, support driving-scene understanding and context-aware decision reasoning~\cite{fu2023drivehuman,wen2024dilu}, while Drive as You Speak connects natural-language passenger requests with driving behavior~\cite{cui2024driveasspeak}. Language-to-action methods further link semantic understanding with execution: GPT-Driver formulates motion planning as language modeling~\cite{mao2023gptdriver}, DriveGPT4 integrates visual and textual information for interpretable driving~\cite{xu2024drivegpt4}, and SimLingo investigates language--action alignment in closed-loop driving~\cite{renz2025simlingo}. Together, these studies advance the translation of semantic intentions into driving behavior. To connect intention-driven reasoning with continuous execution, hierarchical architectures have also been developed. VLM-MPC, LanguageMPC, and on-board LLM--MPC systems couple semantic reasoning with constrained control~\cite{long2026vlmmpc,sha2023languagempc,baumann2025onboard}, while LLM-guided fast--slow reinforcement learning and parallel Actor--Reasoner architectures coordinate relatively slow reasoning with faster action generation~\cite{xu2025human,fang2026actorreasoner}. These advances improve the connection between intention understanding and executable behavior. However, intention-guided ego-vehicle actions also influence surrounding drivers' responses, which subsequently affect the feasibility and realization of the original intentions. Explicitly incorporating this reciprocal influence into intention-guided optimization remains an unresolved challenge in integrating intention-driven and interaction-driven decision-making.

Based on the above analysis, integrating intention reasoning with closed-loop interaction remains challenging for autonomous driving systems. First, interaction-driven decisions operate at millisecond timescales, whereas intentions emerge, evolve, and become observable over seconds. This temporal mismatch hinders their integration into a unified decision loop. Second, the lack of an effective and controllable mapping from intention-driven decision-making to interactive-driven decision-making limits the ability of inferred intentions to guide interactive decision-making and planning.

To bridge this gap, this paper proposes a fast--slow autonomous driving decision-making framework that integrates LLM-based intention reasoning with a parameterized Bayesian--Stackelberg game. In the slow system, real-time scene information, motion histories, and passenger instructions are combined with a static prompt to form the LLM input. The LLM then jointly infers (i) passenger preference parameters for safety, efficiency, and comfort, and (ii) intention-type beliefs, represented as probability distributions over the possible types of key surrounding vehicles. In the fast system, these preference weights and type beliefs parameterize a Bayesian--Stackelberg game that evaluates intention-dependent expected utilities and jointly determines discrete lateral discrete actions and longitudinal continuous acceleration under the parameters and distribution provided by the LLM. At the execution level, a Stanley controller tracks the trajectory, thereby ensuring dynamic feasibility and temporal smoothness of execution.

The main contributions of this paper are summarized as follows:

\begin{enumerate}
    \item An intent-conditioned fast--slow architecture is proposed to asynchronously couple intention reasoning with interactive decision-making, which enables decision-making and planning to achieve real-time, feasible, and effective control under intent guidance.

    \item A slow LLM intention-reasoning module, which provides computational inputs for interactive decision-making, jointly interprets passenger requests and surrounding-vehicle intentions through an accurate and effective intention-to-parameter mapping and prompts based on real-time information.

    \item A fast Bayesian--Stackelberg game ensures that intent-conditioned actions remain rational, predictable, and socially legible under incomplete information, balancing in-cabin preferences with out-cabin interaction consistency.
\end{enumerate}

The remainder of this paper is organized as follows. Section~II formulates the
interactive driving problem. Section~III presents the proposed framework.
Section~\ref{sec:experiments} presents the experimental setup and results.
Finally, Section~\ref{sec:conclusion} concludes this paper.

\section{Problem Formulation}
\label{sec:problem_formulation}

\begin{figure*}[!t]
    \centering
    \includegraphics[width=0.98\textwidth,height=0.78\textheight,keepaspectratio]
    {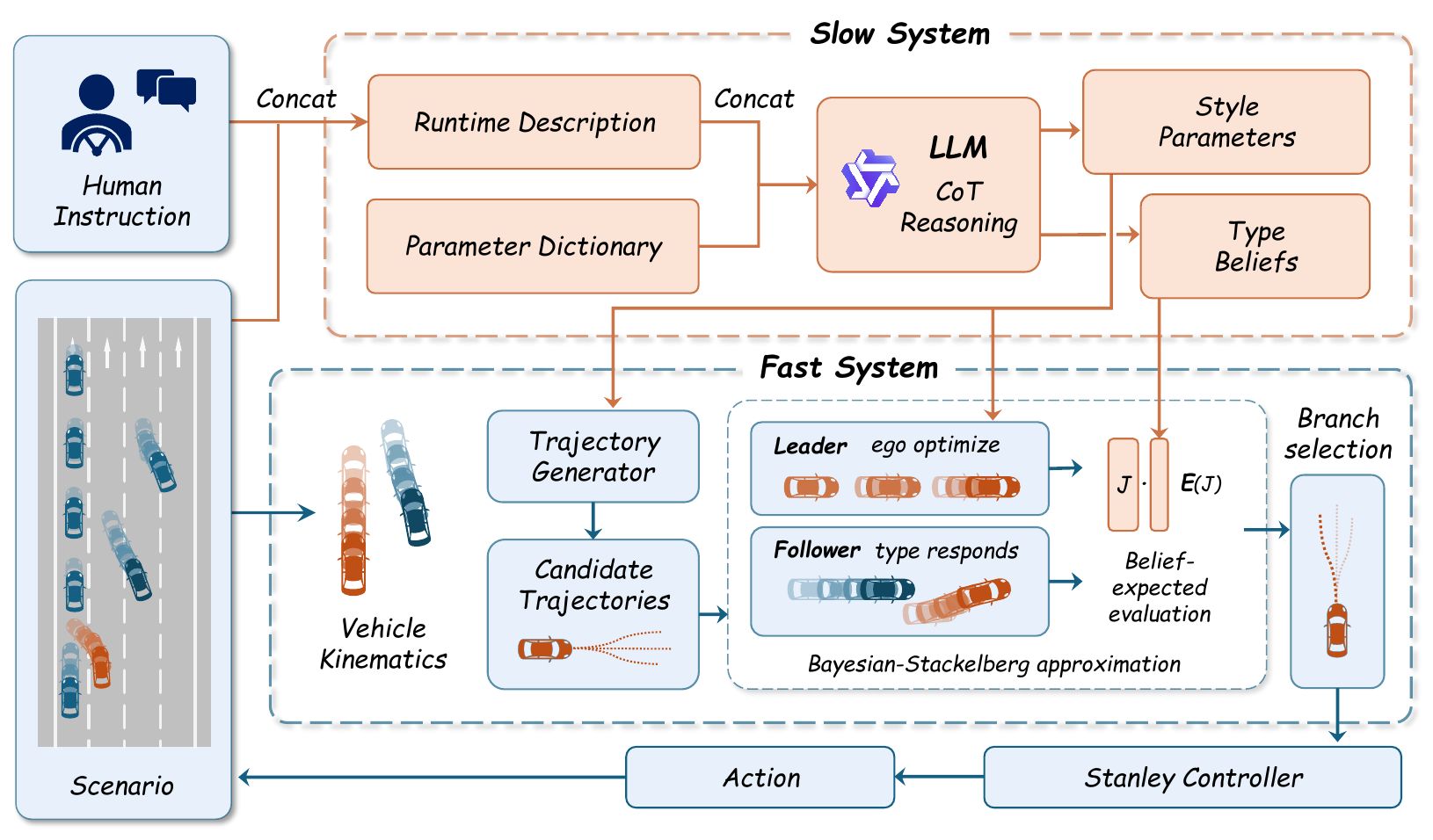}
    \caption{Overall architecture of the proposed intent-conditioned fast--slow
    decision-making framework. The slow system supplies bounded style parameters
    and behavioral-type beliefs; the fast system evaluates candidate trajectories
    through a Bayesian--Stackelberg approximation and executes the selected action.}
    \label{fig:overall_framework}
\end{figure*}

Consider an autonomous ego vehicle making decisions in interactive
traffic, where passenger preferences must be accommodated while
accounting for surrounding-vehicle responses. The problem involves two complementary forms of human
intention. Passenger intentions describe desired driving behavior and can be communicated through natural-language
instructions. Surrounding-driver intentions, in contrast, are
not directly observable. Given passenger instructions, traffic
observations, and road information, the objective is to generate
driving behavior that reflects passenger preferences and
appropriately handles vehicle interactions and driving tasks
under physical and safety constraints. The overall task is
expressed as
\begin{equation}
    \pi:
    \mathcal{I}_k
    \longmapsto
    \left(
    d_{0,k},\Gamma_{0,k},\mathbf{u}_{0,k}
    \right),
    \label{eq:overall_decision_task}
\end{equation}

where $\mathcal{I}_k$ denotes the available information,
$d_{0,k}$ is the behavioral decision, $\Gamma_{0,k}$ is the
reference trajectory, and $\mathbf{u}_{0,k}$ is the vehicle
control input. The mapping $\pi$ represents the complete
decision-making, planning, and control process.

At decision step $k$, the ego vehicle, indexed by $0$, operates
among observable surrounding vehicles
$\mathcal{N}_k=\{1,\ldots,N_k\}$. The state of vehicle
$i\in\{0\}\cup\mathcal{N}_k$ is
\begin{equation}
    \mathbf{x}_{i,k}
    =
    \left[
    p^{x}_{i,k},p^{y}_{i,k},
    v^{x}_{i,k},v^{y}_{i,k},
    \psi_{i,k},a_{i,k},\ell_{i,k}
    \right]^{\top},
    \label{eq:vehicle_state}
\end{equation}

where the components denote position, velocity, heading,
acceleration, and lane index, respectively. The observable
traffic state is
\begin{equation}
    \mathbf{s}_k
    =
    \left\{
    \mathbf{x}_{i,k}
    \right\}_{i\in\{0\}\cup\mathcal{N}_k}.
    \label{eq:observable_traffic_state}
\end{equation}

The information available to the ego vehicle is
\begin{equation}
    \mathcal{I}_k
    =
    \left\{
    \mathcal{H}_k,\mathcal{M}_k,q_k
    \right\},
    \label{eq:available_information}
\end{equation}

where $\mathcal{H}_k$ contains recent traffic observations,
$\mathcal{M}_k$ describes road geometry and navigation
requirements, and $q_k$ is the latest natural-language
passenger instruction.


\section{Intent-Conditioned Fast--Slow Decision-Making System}
\label{sec:methodology}

\subsection{Overall Architecture}
\label{subsec:overall_architecture}

To combine the semantic reasoning capabilities of LLMs with the real-time requirements of vehicle control, this paper proposes an intent-conditioned fast--slow cooperative decision-making framework. The framework operates asynchronously: the slow system independently updates intention-reasoning results, producing bounded model parameters and intention-type beliefs. At each planning step, the fast system reads the latest valid outputs to update the desired speed, lane-change geometry, safety thresholds, and utility weights, and constructs lane-keeping, partial-probing, and complete lane-change candidate branches. After safety filtering, it solves the longitudinal interaction for each feasible branch and selects the one with the highest expected utility for trajectory tracking.

\subsection{Slow System: A LLM intention parameter inference module}
\label{subsec:slow_system}

The slow system jointly interprets passenger requests and surrounding-vehicle
intentions through interaction-object selection, scene encoding, and structured
prompting, converting semantic outputs into bounded model parameters and type
beliefs for the fast system. To limit the game size while preserving critical
interactions, a two-stage selection strategy prioritizes lane topology and
supplements it with spatiotemporal conflicts. First, the nearest preceding
vehicle in the current lane and the nearest preceding and following vehicles
in each adjacent candidate lane are retained. If the selected set remains below
the model capacity, vehicles whose predicted trajectories approach the ego path
within a specified horizon are added, prioritized by their first hazardous-entry
time and minimum predicted distance. Vehicle centers and corners are jointly
projected onto lane centerlines to stabilize selection during lane crossing.
The resulting game set is
\begin{equation}
    \mathcal{K}_k^{\mathrm{game}}
    =
    \operatorname{Trunc}_{N_g}
    \left(
    \mathcal{K}_k^{\mathrm{lane}}
    \cup
    \mathcal{K}_k^{\mathrm{spatiotemporal}}
    \right),
    \qquad N_g=5.
    \label{eq:game_vehicle_set}
\end{equation}

This strategy preserves explicit traffic-topology relationships. The selected
set is shared by the slow and fast systems for intention reasoning and
interaction-game solving, respectively.

For each selected vehicle $i$, its relative state is expressed in a Frenet
frame defined by the current lane:
\begin{equation}
    \begin{aligned}
        \Delta s_{i,k}&=s_{i,k}-s_{0,k},\\
        \Delta l_{i,k}&=l_{i,k}-l_{0,k},\\
        \Delta v_{i,k}&=v_{i,k}-v_{0,k}.
    \end{aligned}
    \label{eq:relative_frenet_state}
\end{equation}

The system maintains a five-frame history,
\begin{equation}
    \mathcal{H}_k
    =
    \left\{
    \mathbf{x}_{0,k-h},\mathbf{o}_{k-h}
    \right\}_{h=0}^{H_L-1},
    \qquad H_L=5,
    \label{eq:slow_history}
\end{equation}

\begin{figure}[!t]
    \centering
    \includegraphics[width=\columnwidth,height=0.78\textheight,keepaspectratio]
    {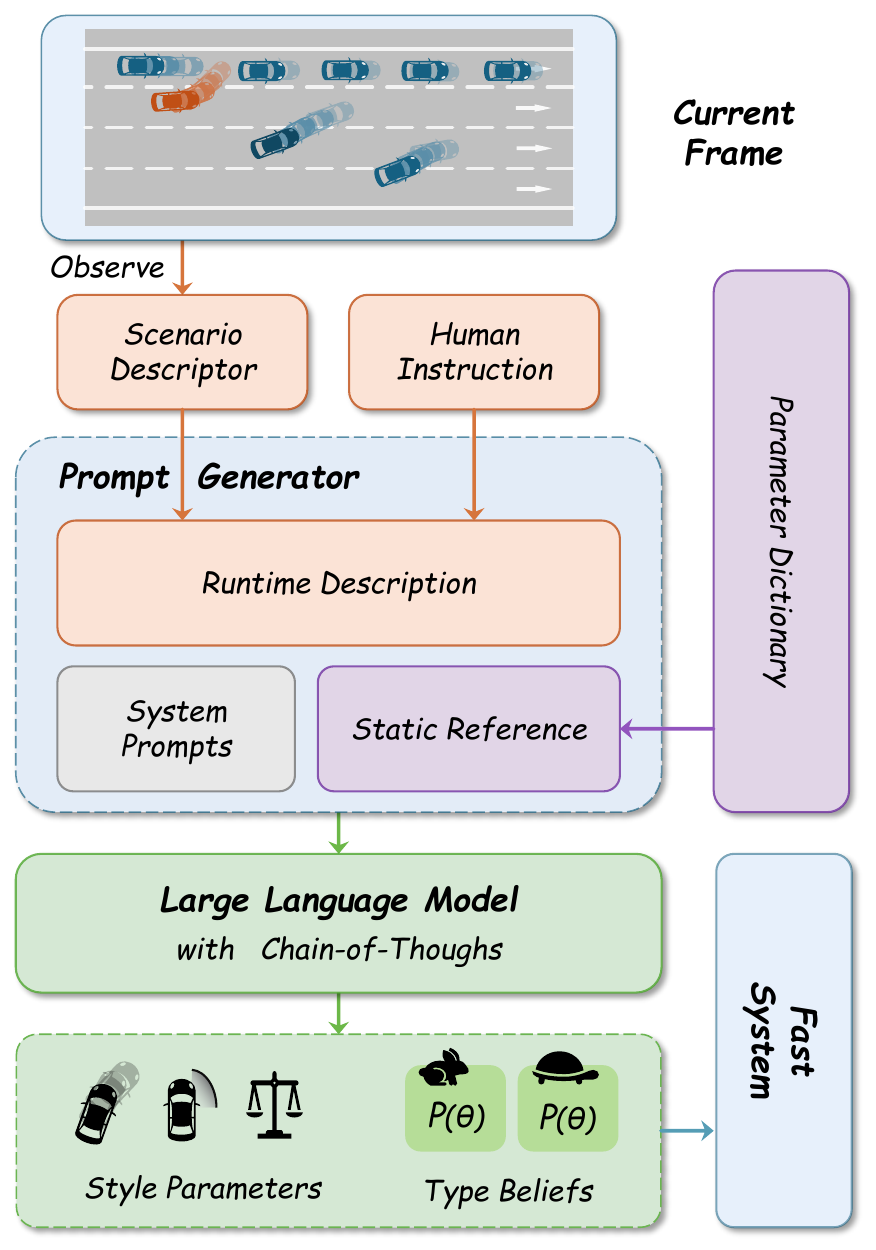}
    \caption{Structured scene encoding and prompt construction in the slow system.
    Runtime information and static references support joint inference of
    passenger-style parameters and surrounding-vehicle type beliefs.}
    \label{fig:prompt_construction}
\end{figure}
where $\mathbf{o}_k$ contains vehicle identifiers, motion states, lane indices,
and relative Frenet coordinates. The history maintains vehicle identity across
asynchronous updates, while the latest relative states provide the primary
numerical prompt inputs. To limit prompt length, the three nearest vehicles
are selected from the game set:
\begin{equation}
    \begin{aligned}
        \mathcal{K}_k^{\mathrm{LLM}}
        &=
        \operatorname{TopK}_{i\in\mathcal{K}_k^{\mathrm{game}}}
        \left(
        -\sqrt{\Delta s_{i,k}^{2}+\Delta l_{i,k}^{2}},\,3
        \right).
    \end{aligned}
    \label{eq:llm_key_vehicle_selection}
\end{equation}

Each target vehicle is encoded as
$\mathbf{e}_{i,k}=[\operatorname{lane}(i,k),\Delta s_{i,k},
\Delta l_{i,k},\Delta v_{i,k}]$, describing its relative lane, interaction
geometry, and motion tendency independently of global coordinates.

The structured prompt combines a static instruction block with a runtime
information block:
\begin{equation}
    \begin{aligned}
        \mathcal{I}_k
        =
        \Big[
        &\mathcal{T}^{\mathrm{sys}};\\
        &\mathcal{T}^{\mathrm{run}}
        \left(
        u_k^{\mathrm{pass}},v_{0,k},a_{0,k},
        \{\mathbf{e}_{i,k}\}_{i\in\mathcal{K}_k^{\mathrm{LLM}}}
        \right)
        \Big].
    \end{aligned}
    \label{eq:structured_prompt}
\end{equation}

The static block specifies the autonomous-driving strategy role, baseline
style library, surrounding-vehicle type definitions, safety parameter ranges,
and JSON output schema. The runtime block contains the current passenger
instruction, ego motion state, and selected vehicle encodings. Separating
fixed rules from the dynamic scene keeps the input compact while providing
consistent semantic constraints for both intention-reasoning tasks.

The LLM first maps the passenger instruction to a driving style
$z_k\in\{\mathrm{Aggressive},\mathrm{Normal},\mathrm{Conservative}\}$
and predicts adjustments around the corresponding baseline parameters.
For each style, the parameter dictionary stores calibrated baseline values
and admissible ranges. The resulting parameters are
\begin{equation}
    \boldsymbol{\rho}_k
    =
    \operatorname{clip}
    \left(
    \bar{\boldsymbol{\rho}}(z_k)+\Delta\boldsymbol{\rho}_k,
    \boldsymbol{\rho}^{\min},\boldsymbol{\rho}^{\max}
    \right).
    \label{eq:style_parameter_update}
\end{equation}

The parameter vector includes
\begin{equation}
    \begin{aligned}
        \boldsymbol{\rho}_k
        =
        \big[
        &v_{0,k}^{+},T_{\mathrm{lc},k},d_{\mathrm{safe},k},
        \kappa_{\mathrm{TTC},k},\\
        &w_{s,k},w_{e,k},w_{c,k},\ldots
        \big]^{\top},
    \end{aligned}
    \label{eq:ego_parameter_vector}
\end{equation}

where $v_{0,k}^{+}$ and $T_{\mathrm{lc},k}$ adjust the desired speed and
lane-change duration, respectively; $d_{\mathrm{safe},k}$ and
$\kappa_{\mathrm{TTC},k}$ regulate safety margins; and $w_{s,k}$, $w_{e,k}$,
and $w_{c,k}$ weight safety, efficiency, and comfort. The desired speed is
computed as
\begin{equation}
    v_{\mathrm{des}}
    =
    \left(v_{\max}^{\mathrm{AV}}+v_{0,k}^{+}\right)c_{v,k},
    \label{eq:desired_speed}
\end{equation}

where $c_{v,k}$ is the style-dependent speed coefficient. Passenger requests
can therefore jointly influence vehicle motion, lane-change geometry,
safety filtering, and game utility, while all parameters remain within
prevalidated ranges.

Meanwhile, the LLM returns a belief distribution over
$\Theta=\{\mathrm{Yield},\mathrm{Normal},\mathrm{Force}\}$
for each selected surrounding vehicle:
\begin{equation}
    \begin{aligned}
        \mathbf{p}_{i,k}
        &=
        [p_{i,k}^{Y},p_{i,k}^{N},p_{i,k}^{F}]^{\top},\\
        \mathbf{p}_{i,k}&\geq0,
        \qquad
        \mathbf{1}^{\top}\mathbf{p}_{i,k}=1.
    \end{aligned}
    \label{eq:llm_type_belief}
\end{equation}

Each type corresponds to fixed motion parameters and utility weights, and
the type beliefs probabilistically weight the corresponding responses.
The LLM can only select or adjust parameters within verified ranges and
response-model sets; it cannot generate arbitrary accelerations or bypass
safety checks.

Intention reasoning runs asynchronously in an independent thread, with
queries issued only when the triggering conditions are satisfied and the
LLM is idle. Invalid vehicle outputs default to the Normal type, while
invalid passenger fields retain the latest valid parameters or use the
Normal profile before the first valid response. The fast system continuously
reads the latest valid results, preventing LLM inference latency from
blocking planning.

\subsection{Fast System: A Byesian--Stackelberg game-theoretic interactive decision-making module}
\label{subsec:fast_system}

The fast system receives the driving-style parameters and
surrounding-vehicle type probabilities supplied by the slow system
and jointly determines lateral maneuvers and longitudinal acceleration
under safety and motion constraints. The fast system constructs a
branch set $\mathcal{B}_k$ containing multiple lateral maneuver options
based on the current lane, navigation candidate lanes, and lane-change
state. Discrete lateral decisions are represented by a finite set of
geometric branches, with continuous longitudinal acceleration optimized
separately for each branch. This avoids directly solving a mixed-integer
nonlinear program while retaining continuous speed control.

For a target-lane branch $b$, the lane-change length is determined by the
ego speed and the corresponding parameters supplied by the slow system:
\begin{equation}
    \begin{aligned}
        L_b
        ={}&
        \operatorname{clip}
        (v_{0,k}T_{\mathrm{lc},k},L_{\min},L_{\max})\\
        &\cdot
        \operatorname{clip}
        \left(
        \frac{d_{\mathrm{lane}}}{L_{\Delta}},0,1
        \right),
    \end{aligned}
    \label{eq:lane_change_length}
\end{equation}

where $T_{\mathrm{lc},k}$ is the lane-change duration parameter and
$d_{\mathrm{lane}}$ is the available longitudinal distance.
A cubic Hermite curve describes the lateral path:
\begin{equation}
    y_b(\ell)=c_3\ell^3+c_2\ell^2+c_1\ell+c_0,
    \qquad 0\leq\ell\leq L_b,
    \label{eq:hermite_curve}
\end{equation}

subject to
\begin{equation}
    \begin{aligned}
        y_b(0)&=0,
        &y_b'(0)&=0,\\
        y_b(L_b)&=r_b y_{\mathrm{tar}},
        &y_b'(L_b)&=\tan(r_b\Delta\psi_{\mathrm{tar}}),
    \end{aligned}
    \label{eq:hermite_boundary}
\end{equation}

where $r_b$ controls the extent of the lateral maneuver, and
$y_{\mathrm{tar}}$ and $\Delta\psi_{\mathrm{tar}}$ denote the target
lateral offset and heading difference, respectively. The curve is sampled
at $0.2\,\mathrm{m}$ intervals and connected to the target-lane centerline
to form the geometric path $\Gamma_b^{\mathrm{geo}}$.

Before interaction-game solving, predicted surrounding-vehicle trajectories
are densified, and geometric conflicts are detected using vehicle dimensions
and relative headings. Branches that violate safety-envelope constraints
are discarded, yielding the feasible set $\mathcal{B}_k^{\mathrm{feas}}$.
This allows passenger preferences to adjust safety margins within
admissible ranges while preserving explicit path-feasibility checks.

For each feasible path, type-conditioned longitudinal rollouts are
constructed. Vehicle motion along the path follows
\begin{equation}
    \begin{aligned}
        s_{j+1}
        &=s_j+v_j\Delta t_j+\frac{1}{2}a_j\Delta t_j^2,\\
        v_{j+1}
        &=v_j+a_j\Delta t_j,
    \end{aligned}
    \label{eq:longitudinal_dynamics}
\end{equation}

subject to $a_{\min}\leq a_j\leq a_{\max}$ and
$0\leq v_j\leq v_{\max}$. Here, $s_j$, $v_j$, and $a_j$ denote
the longitudinal path coordinate, speed, and acceleration at planning
node $j$, respectively, and $\Delta t_j$ is the interval between
consecutive nodes.

Driving performance is evaluated through safety, efficiency, and comfort
rewards. For surrounding vehicle $i$ of type $\theta$, safety at node $j$
of branch $b$ is evaluated using time to collision (TTC) and the arrival-time
difference at the conflict point (TTCP):
\begin{equation}
    R_{\mathrm{safe},i,j}^{b,\theta}
    =
    \max
    \left(
    \operatorname{TTC}_{i,j}^{b,\theta},
    \operatorname{TTCP}_{i,j}^{b,\theta}
    \right).
    \label{eq:pairwise_safety_utility}
\end{equation}

The type beliefs supplied by the slow system determine the expected safety
reward for each interaction object, and the minimum across objects defines
branch safety:
\begin{equation}
    R_{\mathrm{safe},j}^{b}
    =
    \min_{i\in\mathcal{K}_k^{\mathrm{game}}}
    \sum_{\theta\in\Theta}
    p_{i,k}^{\theta}R_{\mathrm{safe},i,j}^{b,\theta}.
    \label{eq:aggregated_safety_utility}
\end{equation}

Thus, branch safety is governed by the most critical interaction object
while accounting for its possible behavioral types. Efficiency is measured
by $R_{\mathrm{eff},j}^{b}=v_j$, and comfort is defined as
\begin{equation}
    R_{\mathrm{comf},j}^{b}
    =
    -\sqrt{(a_j-a_{j-1})^2+\varepsilon},
    \label{eq:comfort_utility}
\end{equation}

penalizing acceleration changes between consecutive planning nodes,
where $\varepsilon>0$ is a smoothing term.

Based on these rewards, the ego vehicle is modeled as the Stackelberg
leader and the key surrounding vehicles as followers with unknown types,
combining leader--follower interaction modeling~\cite{hang2021human}
with a Bayesian representation of behavioral
uncertainty~\cite{huang2024bayesian}. The ego decision consists of a
lateral branch $b\in\mathcal{B}_k^{\mathrm{feas}}$ and its longitudinal
acceleration sequence
$\mathbf{a}_b=[a_1,\ldots,a_{N_r}]^{\top}$, where $N_r$ is the number
of planning nodes. Let $\mathcal{A}_b$ denote the set of acceleration
sequences satisfying \eqref{eq:longitudinal_dynamics} and the associated
speed and acceleration constraints.

For a given ego decision $(b,\mathbf{a}_b)$, surrounding vehicle $i$
of type $\theta$ selects its response acceleration according to
\begin{equation}
    a_i^{*,\theta}(b,\mathbf{a}_b)
    \in
    \arg\max_{a\in\mathcal{A}_i^\theta}
    J_i^\theta(a;b,\mathbf{a}_b),
    \label{eq:type_conditioned_response}
\end{equation}

where $\mathcal{A}_i^\theta$ is the type-dependent discrete acceleration
set, and the follower utility is
\begin{equation}
    \begin{aligned}
        J_i^\theta(a;b,\mathbf{a}_b)
        ={}&
        w_{s,\theta}R_{\mathrm{safe},i}
        +w_{e,\theta}R_{\mathrm{eff},i}\\
        &+w_{c,\theta}R_{\mathrm{comf},i}.
    \end{aligned}
    \label{eq:follower_utility}
\end{equation}

The rewards are evaluated from the predicted motion under the candidate
follower acceleration $a$ and ego decision $(b,\mathbf{a}_b)$.
Different types use different motion parameters and utility weights,
producing distinct responses to the same ego maneuver.

Let
$\boldsymbol{\theta}
=[\theta_i]_{i\in\mathcal{K}_k^{\mathrm{game}}}$
denote the joint type vector. The corresponding follower responses are
collected as
\begin{equation}
    \mathbf{a}_{-0}^{*}
    (\boldsymbol{\theta};b,\mathbf{a}_b)
    =
    \left[
    a_i^{*,\theta_i}(b,\mathbf{a}_b)
    \right]_{i\in\mathcal{K}_k^{\mathrm{game}}}.
    \label{eq:joint_follower_response}
\end{equation}

For a given type realization and its responses, the ego branch utility is
\begin{equation}
    \begin{aligned}
        &J_b\left(
        \mathbf{a}_b,
        \mathbf{a}_{-0}^{*}
        (\boldsymbol{\theta};b,\mathbf{a}_b);
        \mathbf{w}_k
        \right)\\
        &\quad=
        \sum_{j=1}^{N_r}e^{-\lambda t_j}
        \Big(
        w_{s,k}R_{\mathrm{safe},j}^{b,\boldsymbol{\theta}}
        +w_{e,k}R_{\mathrm{eff},j}^{b}\\
        &\hspace{8em}
        +w_{c,k}R_{\mathrm{comf},j}^{b}
        \Big),
    \end{aligned}
    \label{eq:type_conditioned_ego_utility}
\end{equation}

where $\mathbf{w}_k=[w_{s,k},w_{e,k},w_{c,k}]^{\top}$ contains the
passenger-preference weights supplied by the slow system, $t_j$ is the
prediction time at node $j$, and $\lambda$ is the temporal discount
parameter. For a given joint type realization, safety is defined as
\begin{equation}
    R_{\mathrm{safe},j}^{b,\boldsymbol{\theta}}
    =
    \min_{i\in\mathcal{K}_k^{\mathrm{game}}}
    R_{\mathrm{safe},i,j}^{b,\theta_i},
    \label{eq:joint_type_safety_utility}
\end{equation}

using each vehicle's type-conditioned response without probability
weighting.

Assuming conditional independence of surrounding-vehicle types given
the observed information, the probability of a joint type realization
is the product of the individual type probabilities. Accordingly,
the overall ego decision is formulated as
\begin{equation}
    \begin{aligned}
        &(b_k^{*},\mathbf{a}_k^{*})
        \in
        \arg\max_{\substack{
        b\in\mathcal{B}_k^{\mathrm{feas}}\\
        \mathbf{a}_b\in\mathcal{A}_b}}
        \sum_{\boldsymbol{\theta}\in\boldsymbol{\Theta}_k}
        \left(
        \prod_{i\in\mathcal{K}_k^{\mathrm{game}}}
        p_{i,k}^{\theta_i}
        \right)\\
        &\qquad\qquad\cdot
        J_b\left(
        \mathbf{a}_b,
        \mathbf{a}_{-0}^{*}
        (\boldsymbol{\theta};b,\mathbf{a}_b);
        \mathbf{w}_k
        \right),
    \end{aligned}
    \label{eq:bayesian_stackelberg_problem}
\end{equation}

where $\boldsymbol{\Theta}_k$ is the joint type space of the key
surrounding vehicles. This formulation selects the feasible lateral
branch and longitudinal acceleration sequence with the highest expected
utility while accounting for type-dependent surrounding-vehicle responses.

Directly solving \eqref{eq:bayesian_stackelberg_problem} requires
evaluating multiple lateral branches and joint type combinations.
To reduce computational cost, the fast system adopts a one-round
approximation that combines within-branch longitudinal optimization
with utility comparison across branches. For each feasible branch $b$,
the lateral path is fixed, and the previously defined probability-weighted
safety reward $R_{\mathrm{safe},j}^{b}$ is used to optimize the
longitudinal acceleration sequence:
\begin{equation}
    \begin{aligned}
        \mathbf{a}_b^{*}
        =
        \arg\max_{\mathbf{a}_b\in\mathcal{A}_b}\quad
        &\sum_{j=1}^{N_r}e^{-\lambda t_j}
        \Big(
        w_{s,k}R_{\mathrm{safe},j}^{b}\\
        &\quad
        +w_{e,k}R_{\mathrm{eff},j}^{b}
        +w_{c,k}R_{\mathrm{comf},j}^{b}
        \Big).
    \end{aligned}
    \label{eq:ego_longitudinal_optimization}
\end{equation}

The utility weights are validated before optimization. The problem is
solved using CasADi~\cite{andersson2019casadi} with
IPOPT~\cite{wachter2006ipopt}, with state propagation and constraints
covering all planning nodes.

The type-conditioned followers then search for their response
accelerations $a_i^{*,\theta}(b,\mathbf{a}_b^{*})$ to the candidate
ego decision $(b,\mathbf{a}_b^{*})$ according to
\eqref{eq:type_conditioned_response}. These responses and their type
probabilities are used to evaluate the approximate expected utility
$J_b^{*}$ of each branch through vehicle-wise probability-weighted rewards.
The selected branch and acceleration sequence are
\begin{equation}
    \begin{aligned}
        b_k^{*}
        &=
        \arg\max_{b\in\mathcal{B}_k^{\mathrm{feas}}}J_b^{*},\\
        \mathbf{a}_k^{*}
        &=\mathbf{a}_{b_k^{*}}^{*}.
    \end{aligned}
    \label{eq:branch_selection}
\end{equation}

This procedure forms a one-round Bayesian--Stackelberg approximation:
the ego vehicle performs continuous optimization, type-conditioned
followers conduct discrete best-response searches, and the type beliefs
are then used to evaluate the expected utility of each branch.
The method avoids enumerating the $N_\theta^{N_g}$ joint type
combinations, and the follower-response search scales linearly with
the numbers of vehicles and types. It approximates the overall
game-theoretic objective without requiring a full equilibrium solution
over all joint type realizations.

The selected branch determines the ego vehicle's lateral maneuver,
while $\mathbf{a}_k^{*}$ determines its longitudinal motion.
Together, they define the reference trajectory for the subsequent
control module. As traffic observations and slow-system outputs are
updated, the fast system continuously recomputes the ego decision.
Passenger preferences guide the driving objectives through utility
weights, while surrounding-vehicle intentions influence interaction
evaluation through type-conditioned responses, coupling intention-driven
and interaction-driven decision-making.

\subsection{Trajectory Tracking and Control}
\label{subsec:trajectory_control}

After the fast system selects the optimal geometric branch and acceleration
sequence, accelerations at nonuniform planning nodes are interpolated onto
an execution time grid with a $0.0792\,\mathrm{s}$ interval and an
approximately $8\,\mathrm{s}$ horizon. Integrating the longitudinal dynamics
yields the longitudinal path coordinate, which is mapped onto the selected
geometric path to construct a reference trajectory containing position,
heading, speed, and time:
\begin{equation}
    \Gamma_{0,k}^{*}
    =
    \left\{
    x_n,y_n,\psi_n,v_n,\tau_n
    \right\}_{n=0}^{N_o}.
    \label{eq:reference_trajectory}
\end{equation}

Positions beyond the discrete path endpoint are extrapolated along its
terminal tangent to maintain a continuous trajectory extension.

A Stanley controller~\cite{thrun2006stanley} computes the raw front-wheel steering angle from the
heading error $e_{\psi,k}$ and lateral error $e_{y,k}$:
\begin{equation}
    \delta_k^{\mathrm{raw}}
    =
    k_{\psi}e_{\psi,k}
    +
    \operatorname{atan2}
    \left(
    -k_e e_{y,k},
    \max(v_{0,k},0.1)
    \right),
    \label{eq:stanley_raw}
\end{equation}

where $k_\psi$ and $k_e$ are the heading- and lateral-error feedback gains,
respectively. The steering angle is further constrained by mechanical
limits, lateral acceleration, and steering rate, while the current
longitudinal command is taken from the optimal acceleration sequence.
Vehicle states and observations are updated after execution for the next
planning cycle, closing the interaction-aware decision-making and control
loop guided by passenger preferences and probabilistic intentions.

\begin{algorithm}[t]
\caption{LLM-driven intent-conditioned interactive decision-making framework}
\label{alg:asynchronous_decision}

\KwIn{Passenger instruction $u_k^{\mathrm{pass}}$, vehicle states $S_k$,
predictions $P_k$, road and navigation information $M_k$}

\KwOut{Reference trajectory $\Gamma_{0,k}^{*}$, acceleration
$\mathbf{a}_{k}^{*}$, steering angle $\delta_{k}^{\mathrm{cmd}}$}

\tcp*[l]{Reasoning Module}
Initialize history buffer $\mathcal{H}\leftarrow[\,]$ and latest valid result
$\mathcal{R}\leftarrow\mathcal{R}^{\mathrm{Normal}}$\;

$\mathcal{K}_{k}^{\mathrm{game}}
\leftarrow\operatorname{SelectGame}(S_k,P_k,M_k)$\;

$\mathcal{H}\leftarrow\mathcal{H}.\operatorname{Add}(S_k)$\;

\If{$\operatorname{Trigger}(u_k^{\mathrm{pass}},\mathcal{H})$ 
and LLM is idle}{
    $\mathcal{K}_{k}^{\mathrm{LLM}}
    \leftarrow\operatorname{TopK}
    (\mathcal{K}_{k}^{\mathrm{game}},3)$\;
    
    $\mathcal{I}_k\leftarrow
    \mathcal{T}(u_k^{\mathrm{pass}},S_k,
    \mathcal{K}_{k}^{\mathrm{LLM}})$\;
    
    $\operatorname{AsyncQuery}(\mathcal{I}_k)$\;
}

$\mathcal{R}\leftarrow
\operatorname{Validate}
(\operatorname{ReadLatest}(\mathcal{R}))$\;

$(\boldsymbol{\rho}_k,\{\mathbf{p}_{i,k}\})
\leftarrow\mathcal{R}$\;

\tcp*[l]{Decision Module}
$\mathcal{B}_k\leftarrow
\operatorname{GenerateBranches}
(S_k,M_k,\boldsymbol{\rho}_k)$\;

$\mathcal{B}_{k}^{\mathrm{feas}}\leftarrow
\operatorname{Filter}
(\mathcal{B}_k,P_k,\boldsymbol{\rho}_k)$\;

\ForEach{$b\in\mathcal{B}_{k}^{\mathrm{feas}}$}{
    $\mathbf{a}_{b}^{*}\leftarrow
    \operatorname{SolveEgo}(b,\boldsymbol{\rho}_k)$\;
    
    $\mathcal{A}_{b}^{\mathrm{SV}}\leftarrow
    \operatorname{BestResponse}
    (b,\mathcal{K}_{k}^{\mathrm{game}},\Theta)$\;
    
    $J_b^{*}\leftarrow
    \operatorname{Evaluate}
    (b,\mathbf{a}_{b}^{*},
    \mathcal{A}_{b}^{\mathrm{SV}},
    \{\mathbf{p}_{i,k}\})$\;
}

$b_k^{*}\leftarrow
\arg\max_{b\in\mathcal{B}_{k}^{\mathrm{feas}}}J_b^{*}$\;

\tcp*[l]{Control Module}
$(\Gamma_{0,k}^{*},\mathbf{a}_{k}^{*})\leftarrow
\operatorname{ConstructTrajectory}
(b_k^{*},\mathbf{a}_{b_k^{*}}^{*})$\;

$\delta_{k}^{\mathrm{cmd}}\leftarrow
\operatorname{Stanley}(S_k,\Gamma_{0,k}^{*})$\;

\end{algorithm}

\section{Experiments and Analysis}
\label{sec:experiments}

This section evaluates the proposed framework through intention-inference
assessment, comparative and ablation studies, passenger-instruction
experiments, and real-vehicle validation. These experiments examine
the accuracy of surrounding-vehicle intention inference, overall driving
performance, the contribution of type beliefs to interactive decisions,
and adaptation to passenger preferences and changing requests.
Field experiments further assess the executability of the framework
in real-vehicle interactions. first introduce the
experimental setup, followed by intention-reasoning evaluation and ablation
studies with two interaction cases. Then compare different decision-making
approaches and examine responses to passenger instructions. Finally,
real-vehicle experiments assess physical executability.

\subsection{Experimental Settings}
\label{subsec:experimental_setup}

\subsubsection{Vehicle Modeling}

To construct heterogeneous traffic, background vehicles are categorized as
Aggressive, Normal, and Cautious. All types share the same IDM
car-following~\cite{treiber2000idm} and MOBIL
lane-changing~\cite{kesting2007mobil} models, with behavioral differences
represented by desired speed, time headway, standstill gap, and maximum
acceleration. Maximum entropy inverse reinforcement learning~\cite{ziebart2008maximum} is then used
to calibrate the driving preferences of each driver type. The ego vehicle's
slow system uses \texttt{qwen-flash-2025-07-28} for intention reasoning,
with the temperature set to 0.

\begin{figure}[!b]
    \centering
    \includegraphics[width=\columnwidth,height=0.78\textheight,keepaspectratio]
    {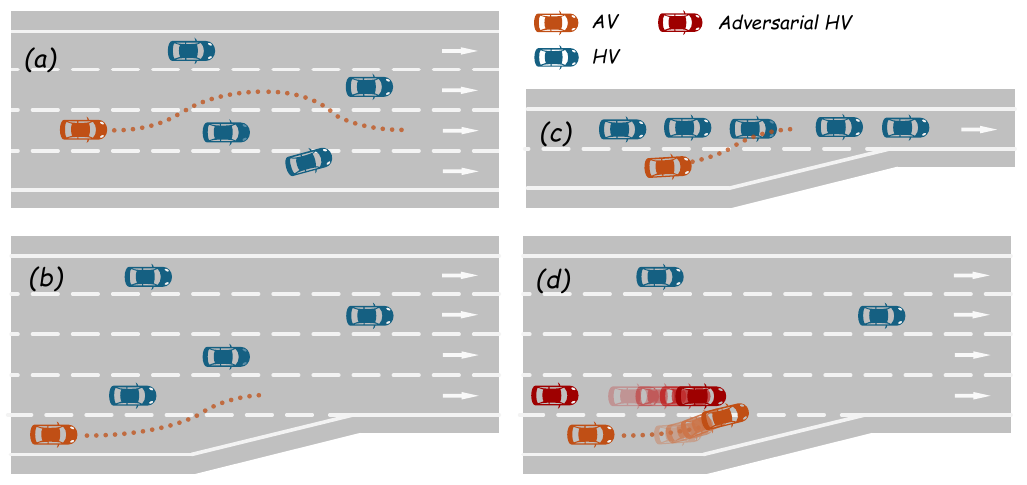}
    \caption{Simulation scenarios: (a) highway cruising, (b) ramp merging,
    (c) dense-traffic cut-in, and (d) adversarial blocking. Vehicle colors
    distinguish the AV, human-driven vehicles, and adversarial human-driven
    vehicles.}
    \label{fig:simulation_scenarios}
\end{figure}

\begin{figure*}[!b]
    \centering
    \includegraphics[width=\textwidth,height=0.78\textheight,keepaspectratio]
    {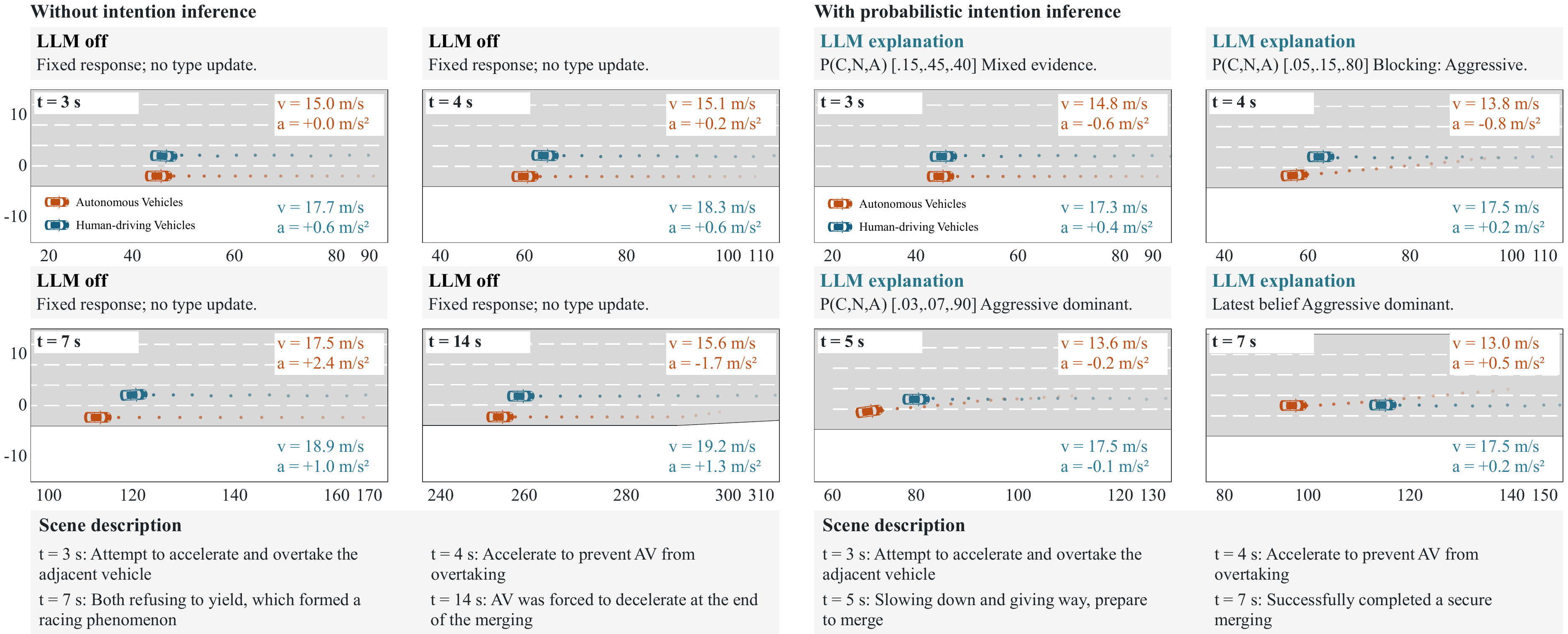}
    \caption{Adversarial blocking case: left, without intention inference;
    right, with probabilistic intention inference. Scene snapshots, displayed
    reasoning outputs, and fast-system decisions illustrate the change in
    passing order.}
    \label{fig:blocking_case}
\end{figure*}

\subsubsection{Interaction Environments}

The simulation is built on the open-source
\textit{highway-env} platform~\cite{highway_env} and includes four scenarios:
highway cruising, ramp merging, adversarial blocking, and dense-traffic
cut-in, as shown in Fig.~\ref{fig:simulation_scenarios}. Highway cruising
and ramp merging are used to compare overall driving performance, whereas
adversarial blocking and dense-traffic cut-in examine the effect of type
beliefs on interactive decision-making. Test conditions are generated by
randomizing the initial states of background vehicles. Each scenario is
evaluated over the same 50 random seeds.

\subsection{LLM Intention-Reasoning Accuracy}
\label{subsec:llm_evaluation}

\begin{figure*}[!t]
    \centering
    \includegraphics[width=\textwidth,height=0.78\textheight,keepaspectratio]
    {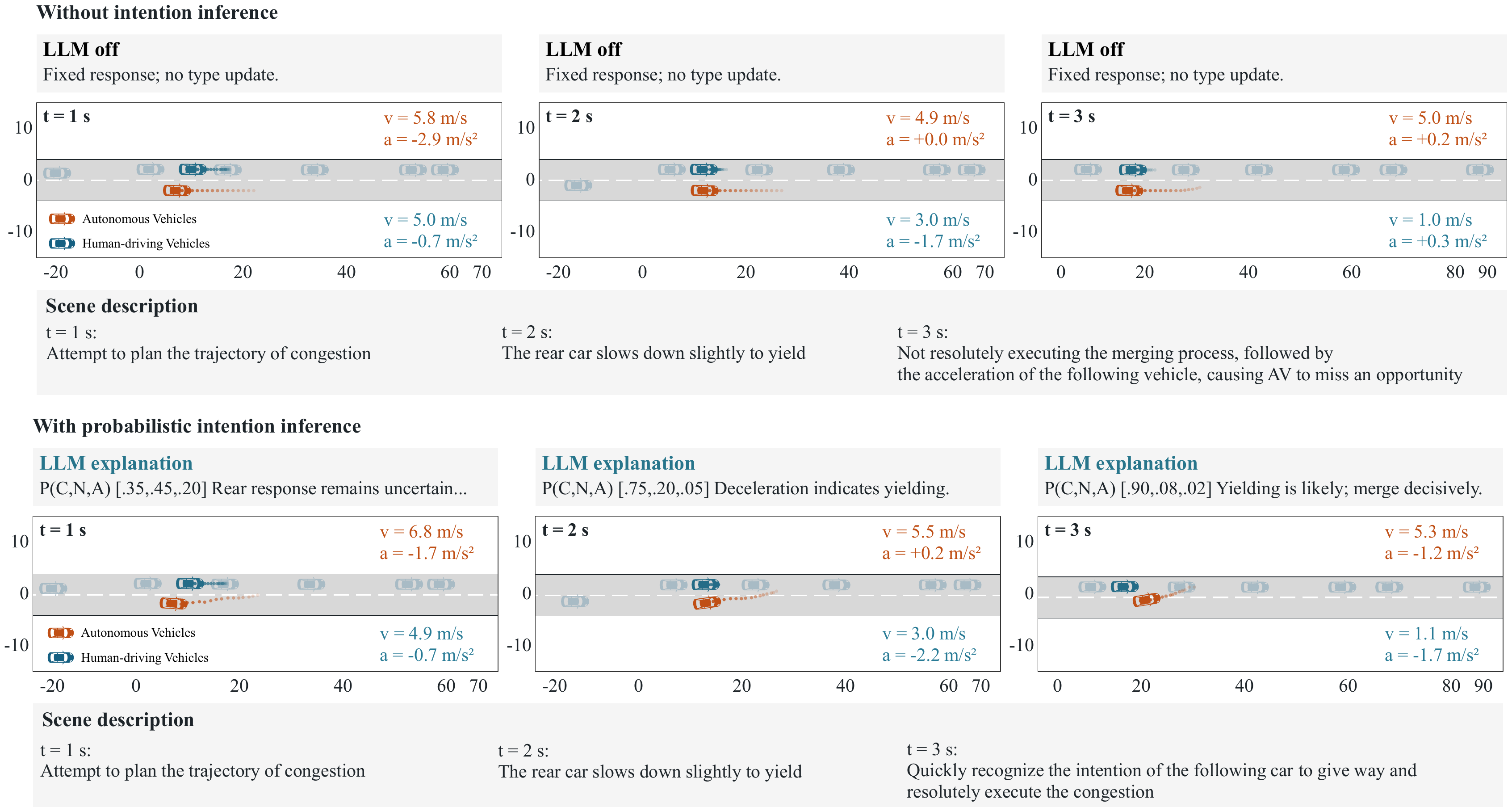}
    \caption{Dense-traffic cut-in case: top, without intention inference;
    bottom, with probabilistic intention inference. The displayed snapshots show
    how a yielding response affects gap acceptance and commitment.}
    \label{fig:cut_in_case}
\end{figure*}

To evaluate the LLM's ability to infer surrounding-vehicle behavioral types,
we analyze the Full Model's reasoning outputs over 50 random seeds in the
dense-traffic cut-in scenario. A vehicle--query sample is defined as one
three-class probability vector returned for a vehicle included in the prompt.
A prediction is correct when its highest-probability type matches the ground
truth. Table~\ref{tab:llm_inference} summarizes the results.

\begin{table*}[t]
    \centering
    {\caption{LLM intention-reasoning accuracy.}
    \label{tab:llm_inference}}
    \resizebox{\textwidth}{!}{%
    \begin{tabular}{lccccc}
        \toprule
        Evaluation Subset
        & Query Samples
        & Accuracy (\%)
        & Macro-F1
        & Brier Score
        & Force vs.\ Non-Force Accuracy (\%) \\
        \midrule
        All vehicles
        & 1332 & 70.9 & 0.702 & 0.427 & 84.6 \\
        Key vehicles
        & 523 & 96.9 & 0.960 & 0.158 & 99.8 \\
        Background vehicles
        & 809 & 54.0 & 0.533 & 0.601 & 74.8 \\
        \bottomrule
    \end{tabular}}
\end{table*}

The overall three-class accuracy is 70.9\%, reaching 96.9\% for key
vehicles and 54.0\% for background vehicles. The mean response latency is
$0.97\,\mathrm{s}$. The key-vehicle Brier score~\cite{brier1950verification} is 0.158, below the uniform-prediction value of
0.667, indicating that the probability outputs both support accurate
classification and assign greater probability mass to the true types.

Key vehicles interact directly with the ego vehicle, providing stronger
type evidence through acceleration, deceleration, and gap changes.
Background vehicles exhibit weaker interactions, and their behaviors overlap
across types, making recognition more difficult. Background-vehicle accuracy
increases from 48.8\% at the first observation to 54.0\% across repeated
observations. Normal vehicles account for 38.7\% of these samples, so the
overall accuracy exceeds the majority-class baseline by 15.3 percentage
points. These results indicate that, under the evaluated conditions, the
LLM distinguishes the types of decision-critical vehicles effectively.

\subsection{Ablation Study}
\label{subsubsec:ablation}

To isolate the contribution of surrounding-vehicle type beliefs, we compare
the Full Model with Uniform Belief. The Full Model uses the LLM's soft type
probabilities and retains the complete candidate action set, whereas Uniform
Belief fixes the type probabilities at $[1/3,1/3,1/3]$.

The experiment is conducted in the dense-traffic cut-in scenario, with the
passenger instruction ``I'm late for work'' provided before each run.
Table~\ref{tab:ablation} reports the results.

\begin{table}[t]
    \centering
    \caption{Type-belief ablation results over 50 random seeds in the
    dense-traffic cut-in scenario.}
    \label{tab:ablation}
    \footnotesize
    \setlength{\tabcolsep}{2pt}
    \begin{tabular*}{\columnwidth}{@{\extracolsep{\fill}}lcccc@{}}
        \toprule
        Method
        & \shortstack{SR\\(\%) $\uparrow$}
        & \shortstack{Collisions\\$\downarrow$}
        & \shortstack{Avg.\ Merge\\Time (s) $\downarrow$}
        & \shortstack{Avg.\ Speed\\(m/s) $\uparrow$} \\
        \midrule
        Full Model
        & 100.0 (50/50) & 0 & 13.80 & 6.97 \\
        Uniform Belief
        & 74.0 (37/50) & 13 & 19.43 & 6.99 \\
        \bottomrule
    \end{tabular*}
\end{table}

\begin{table*}[!b]
    \centering
    \caption{Simulation performance of different decision-making methods.}
    \label{tab:method_comparison}
    \resizebox{\textwidth}{!}{%
    \begin{tabular}{llcccc}
        \toprule
        Scenario
        & Method
        & SR (\%) $\uparrow$
        & Average Speed (m/s) $\uparrow$
        & Acceleration Variance ($\mathrm{m^2/s^4}$) $\downarrow$
        & Min TTC (s) $\uparrow$ \\
        \midrule
        \multirow{6}{*}{Highway cruising}
        & DiLu
        & 78 & 23.30 & 0.43 & 23.92 \\
        & DQN
        & 48 & 24.52 & 6.17 & 7.45 \\
        & PPO
        & 100 & 22.47 & 0.41 & 31.88 \\
        & THCAD
        & 100 & 25.46 & 0.38 & 8.65 \\
        & Ours--Urgent
        & 100 & 27.76 & 0.12 & 9.32 \\
        & Ours--Unhurried
        & 100 & 27.30 & 0.10 & 10.54 \\
        \midrule
        \multirow{6}{*}{Ramp merging}
        & DiLu
        & 46 & 15.88 & 2.01 & 7.59 \\
        & DQN
        & 64 & 18.69 & 3.72 & 2.62 \\
        & PPO
        & 70 & 16.31 & 1.96 & 5.21 \\
        & THCAD
        & 84 & 14.51 & 0.32 & 18.93 \\
        & Ours--Urgent
        & 100 & 23.16 & 0.97 & 10.32 \\
        & Ours--Unhurried
        & 100 & 22.81 & 0.93 & 10.55 \\
        \bottomrule
    \end{tabular}}
\end{table*}

The Full Model completes all 50 episodes without collision, whereas Uniform
Belief succeeds in 37 episodes and collides in 13. The average merge time is $13.80\,\mathrm{s}$ for the Full Model, compared with $19.43\,\mathrm{s}$ for Uniform Belief, while their average
speeds are nearly identical. These results indicate that the primary benefit
of type beliefs is more reliable task completion rather than increased
travel speed.

To explain how type beliefs affect decisions, we compare adversarial-blocking
cases with identical initial conditions, as shown in
Fig.~\ref{fig:blocking_case}. Without effective type inference, the ego
vehicle accelerates at $t=3\,\mathrm{s}$ to merge ahead, after which the
interacting vehicle accelerates to block the maneuver. Both vehicles
continue competing for the same gap, forcing the ego vehicle to brake near
the end of the merging lane at $t=14\,\mathrm{s}$. After observing the
blocking behavior, the Full Model increases its belief in the Force type,
abandons the overtake, and decelerates at $t=5\,\mathrm{s}$, completing
the merge behind the interacting vehicle at $t=7\,\mathrm{s}$. This case
illustrates how competitive-intention inference promotes an early adjustment
of the passing order and avoids sustained acceleration competition.

The dense-traffic cut-in case illustrates the effect of intention inference
on gap utilization, as shown in Fig.~\ref{fig:cut_in_case}. Without effective
type inference, the ego vehicle approaches the lane boundary but fails to
exploit the adjacent vehicle's deceleration, abandons the cut-in, and returns
to its original lane. The following vehicle then closes the gap, leaving the
ego vehicle in a repeated probing-and-retreating process that eventually
results in a collision. After observing the deceleration, the Full Model
increases its belief in the Yield type, promptly commits to the cut-in,
and completes the merge. This case shows how intention inference converts
a yielding response into an actionable merging opportunity, supporting
successful task completion.

\begin{figure*}[!t]
    \centering
    \includegraphics[width=\textwidth,height=0.38\textheight,keepaspectratio]
    {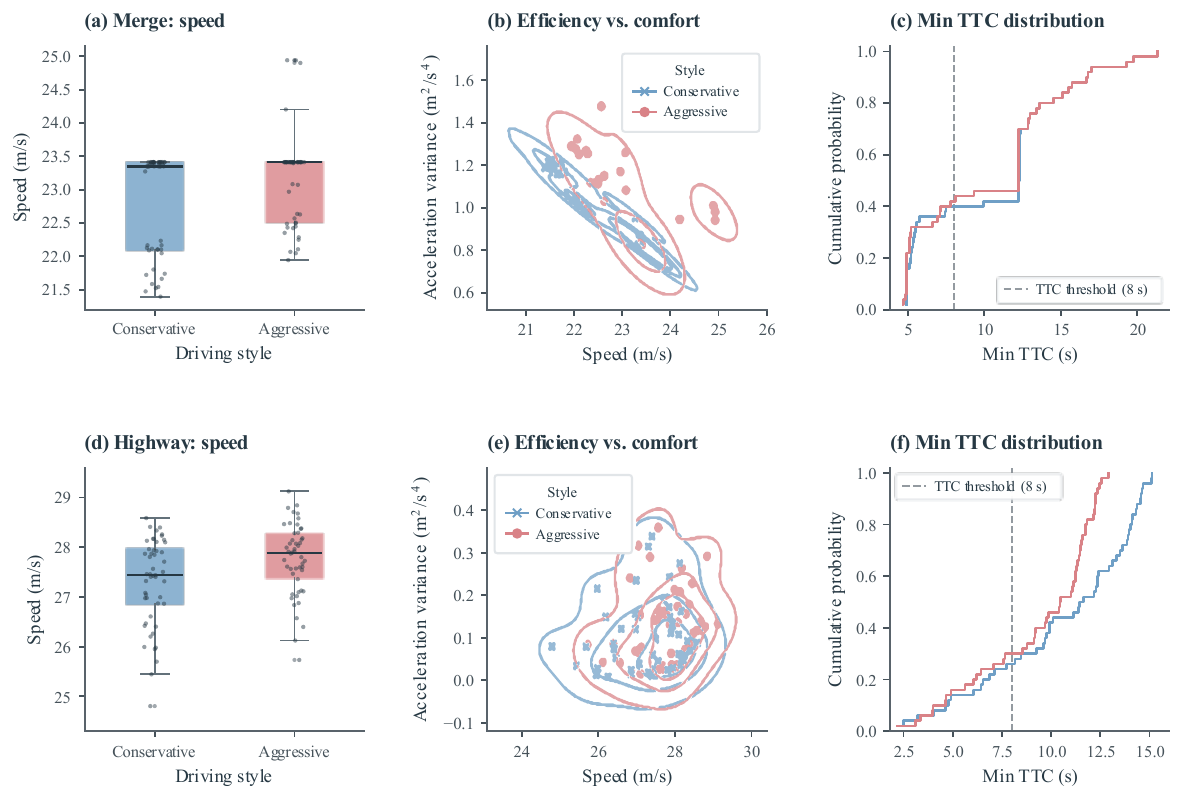}
    \caption{Passenger-style statistics in the merging (top) and
    highway-cruising (bottom) scenarios: speed distributions,
    efficiency--comfort distributions, and minimum-TTC cumulative
    distributions. Blue denotes Conservative and red denotes Aggressive.}
    \label{fig:passenger_response_statistics}
\end{figure*}

\subsection{Multi-Scenario Application and Performance Evaluation}
\label{subsec:method_comparison}

We compare the proposed method with DQN~\cite{mnih2015dqn},
PPO~\cite{schulman2017ppo}, DiLu~\cite{wen2024dilu}, and
THCAD~\cite{xu2025human} in highway-cruising and ramp-merging scenarios.
We also evaluate the proposed method under urgent and time-insensitive
passenger requests. Table~\ref{tab:method_comparison} summarizes the results.


\begin{figure*}[!t]
    \centering
    \includegraphics[width=\textwidth,height=0.72\textheight,keepaspectratio]
    {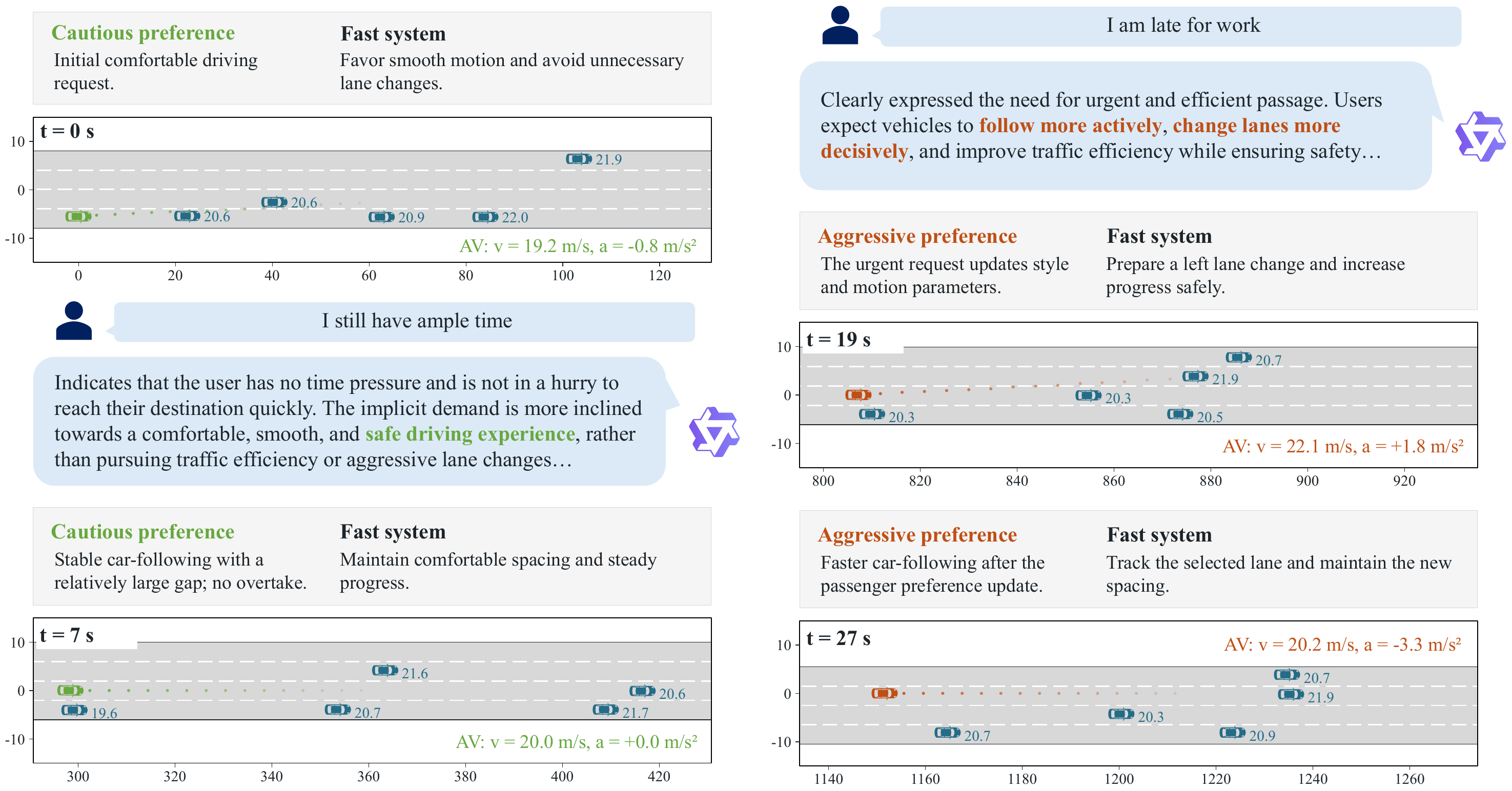}
    \caption{Online response to a passenger instruction change from a
    time-insensitive request to an urgent travel request. Scene snapshots
    and the displayed slow- and fast-system outputs illustrate the behavioral
    transition.}
    \label{fig:passenger_intent_case}
\end{figure*}

The available results show that PPO, THCAD, and the proposed method all
achieve a 100\% success rate in highway cruising. In the more interactive
ramp-merging scenario, the proposed method maintains a 100\% success rate,
whereas DiLu, DQN, PPO, and THCAD achieve 46\%, 64\%, 70\%, and 84\%,
respectively. These results provide preliminary evidence that explicitly
accounting for interaction responses and type uncertainty improves the
reliability of complex merging maneuvers.

The methods exhibit different safety--efficiency--comfort trade-offs.
PPO achieves a larger Min TTC in highway cruising but a lower average
speed, while DQN attains a relatively high speed with substantial
acceleration fluctuations. In ramp merging, THCAD maintains a larger
safety margin and lower acceleration variance at a lower average speed.
Under the urgent instruction, the proposed method achieves an average
speed of $27.76\,\mathrm{m/s}$ and an acceleration variance of
$0.12\,\mathrm{m^2/s^4}$ in highway cruising. In ramp merging, it
achieves an average speed of $23.16\,\mathrm{m/s}$ and a Min TTC of
$10.32\,\mathrm{s}$.

To examine whether natural-language requests influence vehicle behavior
through model parameters, we compare ``I'm late for work'' and ``I still
have ample time'' under identical traffic flows and random seeds.
Speed distributions, joint efficiency--comfort distributions, and
cumulative Min TTC distributions are compared to examine the full chain
from language input and parameter mapping to vehicle trajectories.
As shown in Fig.~\ref{fig:passenger_response_statistics}, urgent requests
generally produce higher speeds, whereas time-insensitive requests yield
lower acceleration variance. In some scenarios, urgent requests also
result in slightly lower Min TTC. These results across multiple metrics demonstrate that the system accurately responds to passenger requests across multiple dimensions while maintaining safe and appropriate driving behavior, effectively integrating intention-driven and interaction-driven decision-making.

A cruising case further illustrates the response
to an online passenger-instruction change, as shown in
Fig.~\ref{fig:passenger_intent_case}. The initial instruction,
``I still have ample time,'' is interpreted as a conservative preference.
By $t=7\,\mathrm{s}$, the ego vehicle has established stable car-following
with a relatively large gap and does not initiate a lane change to pursue
a higher speed. At $t=19\,\mathrm{s}$, the instruction changes to
``I'm late for work.'' The slow system increases the emphasis on
efficiency and updates the motion parameters, after which the fast system
initiates a left lane change and accelerates. By $t=27\,\mathrm{s}$,
the ego vehicle has established a new steady following state at a
higher speed and with a shorter gap. This case illustrates how an
online semantic preference change is translated through parameter
updates into consistent longitudinal and lateral behavior, while
planning continues during slow-system updates.

\subsection{Field Testing and Real-Vehicle Validation}
\label{subsec:real_vehicle}

\begin{figure}[!t]
    \centering
    \includegraphics[width=\columnwidth]
    {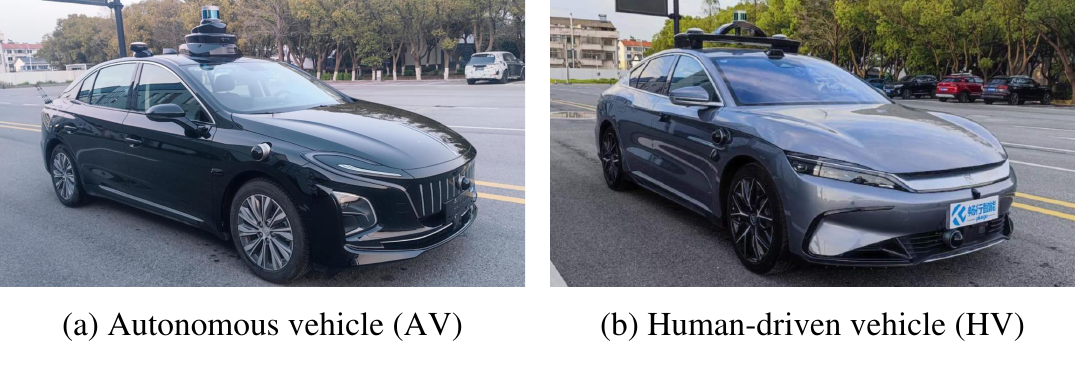}
    \caption{Experimental vehicles for interactive lane-change validation:
    (a) black Hongqi autonomous vehicle (AV);
    (b) silver BYD human-driven vehicle (HV).}
    \label{fig:test_vehicles}
\end{figure}

Real-vehicle experiments were conducted on a two-way, two-lane road
in the western area of the Tongji Smart Town test site. The
autonomous vehicle (AV) was a black Hongqi sedan, and the
human-driven vehicle (HV) was a silver BYD sedan, as shown in
Fig.~\ref{fig:test_vehicles}. The AV was required to
merge from the inner lane into the outer lane before reaching
the intersection. The HV driver exhibited different behavioral
responses to the AV's merging maneuver.

\begin{figure*}[!t]
    \centering
    \includegraphics[width=\textwidth]
    {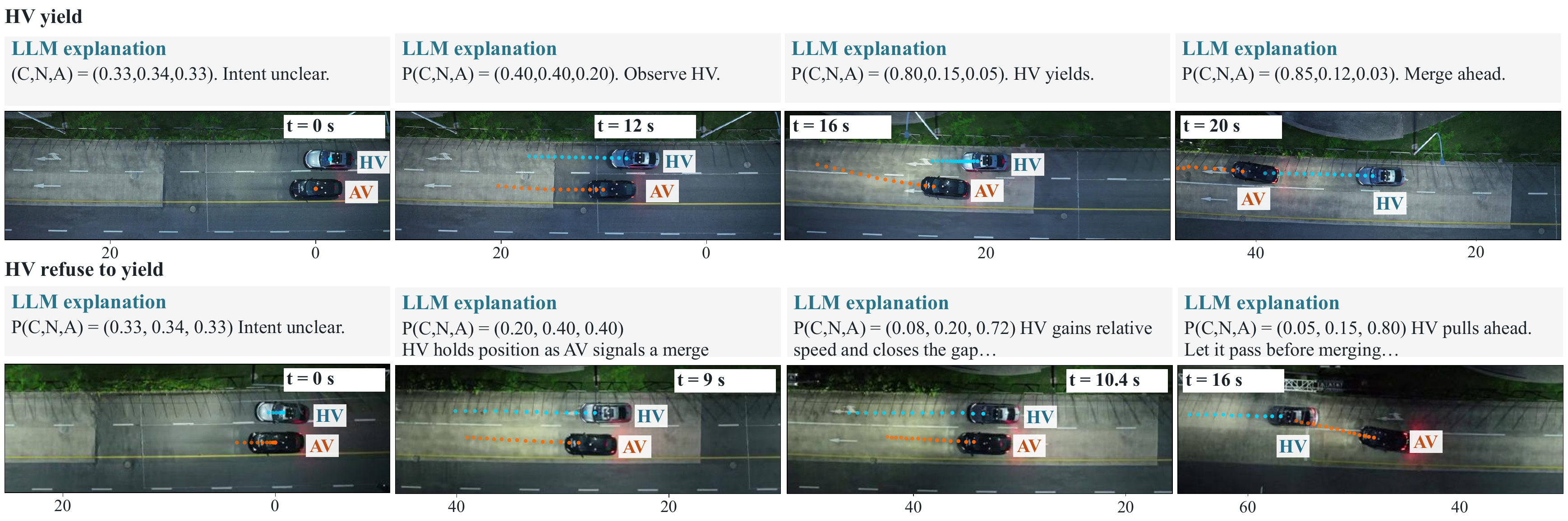}
    \caption{Real-vehicle lane-changing interactions: the AV merges ahead
    of a yielding HV (top) and behind a competing HV (bottom).
    Time progresses from left to right.}
    \label{fig:real_vehicle_validation}
\end{figure*}

Fig.~\ref{fig:real_vehicle_validation} presents two representative
lane-changing sequences with intention inference enabled. In both cases,
the AV is initially positioned alongside the HV and approaches the target
lane to convey its merging intention. In the yielding case (top row),
the AV approaches the lane boundary at $t=12\,\mathrm{s}$. The HV
decelerates at $t=16\,\mathrm{s}$, providing behavioral evidence of
yielding and creating an available gap. The slow system interprets this
response as a yielding tendency, and the fast system uses the gap to
complete the merge ahead of the HV at $t=20\,\mathrm{s}$.

In the competing case (bottom row), the AV approaches the target lane
at $t=9\,\mathrm{s}$, but the HV accelerates and closes the gap at
$t=10.4\,\mathrm{s}$. The inferred type belief shifts toward a competing
response. Accordingly, the fast system reduces the AV's speed and adjusts
the passing order, allowing the HV to proceed first and completing the
lane change behind it at $t=16\,\mathrm{s}$.

These sequences illustrate motion-based intention communication and
adaptation to different human responses: observed HV behavior informs
the slow system's intention inference, while the fast system translates
the resulting type beliefs into longitudinal motion and lane-change
decisions. Full video recordings of the experiments are available at
\url{https://redwhiskeredbulbul.github.io/llmgame/}.

\section{Conclusion}
\label{sec:conclusion}
Accommodating passenger preferences while maintaining appropriate
interactions with surrounding vehicles remains a key challenge in
autonomous driving. This paper proposes an intention- and
interaction-driven fast--slow decision-making framework that
integrates LLM reasoning with a Bayesian--Stackelberg game to address
this challenge. Experiments demonstrate accurate intention-type
recognition for key surrounding vehicles. Ablation studies and
comparisons with other decision-making methods show that inferred
type beliefs support reliable task completion and efficient
interactive driving. Passenger-instruction experiments further
demonstrate differentiated driving behavior and online adaptation
to changing requests while maintaining safety and ride comfort.
Real-vehicle experiments illustrate the practical feasibility of
the framework under yielding and competing surrounding-vehicle
responses. Together, these results support the effectiveness of
coupling intention understanding with interactive decision-making
for personalized autonomous driving. Future work will extend the
evaluation to more diverse traffic conditions and investigate
robustness to uncertainty and delays in intention estimation.

%

%
%
%
\bibliographystyle{IEEEtran}
\bibliography{references}

\raggedbottom
\begin{IEEEbiography}[{\includegraphics[width=1in,height=1.25in,clip,keepaspectratio]{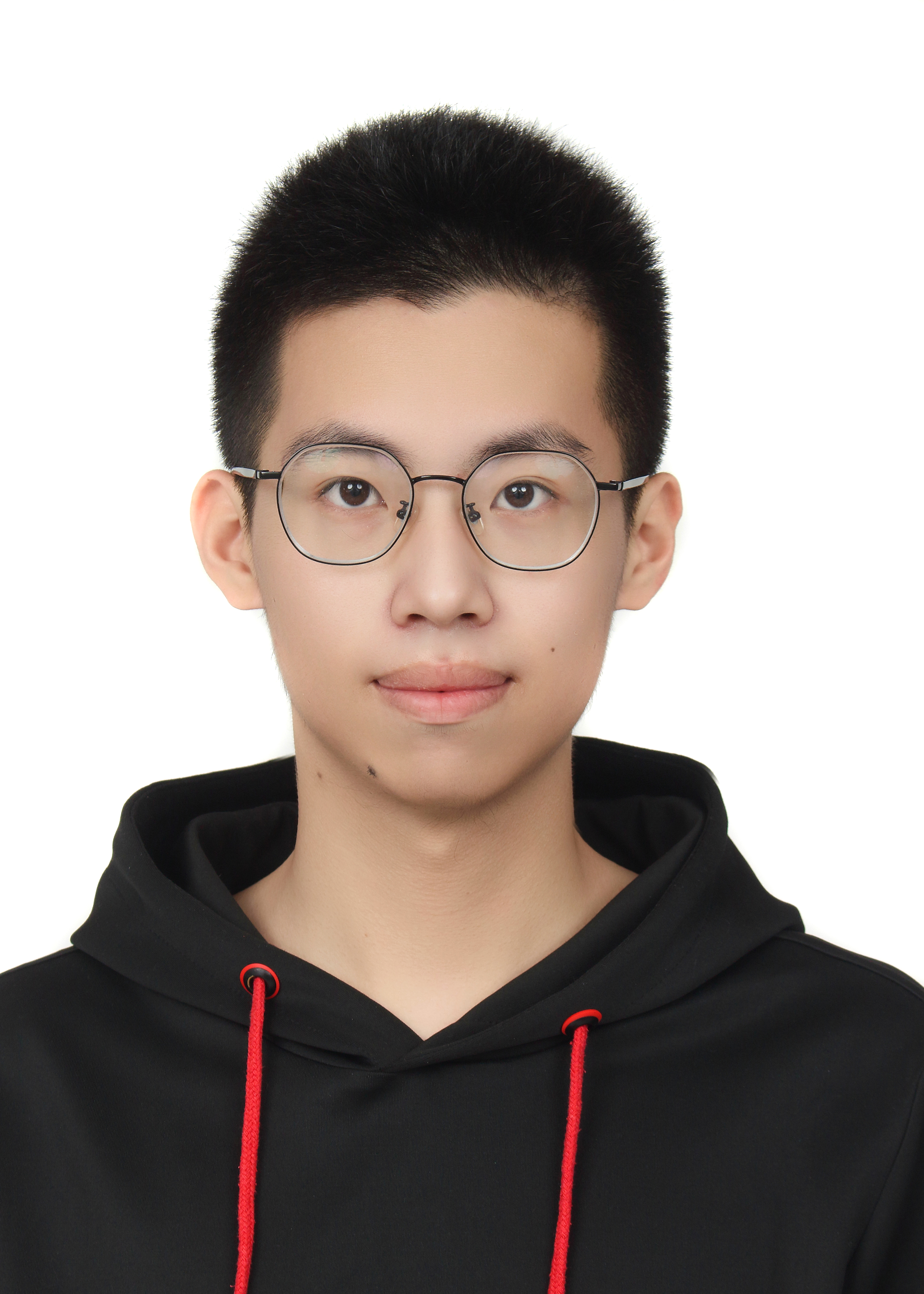}}]{Hai Lin}
received the B.S. degree in transportation engineering from Tongji University, Shanghai, China. He is currently pursuing the Ph.D. degree with the Department of Traffic Engineering, Tongji University, Shanghai, China. His main research interests include improving and evaluating the decision-making and planning capabilities of autonomous driving systems.
\end{IEEEbiography}

\begin{IEEEbiography}[{\includegraphics[width=1in,height=1.25in,clip,keepaspectratio]{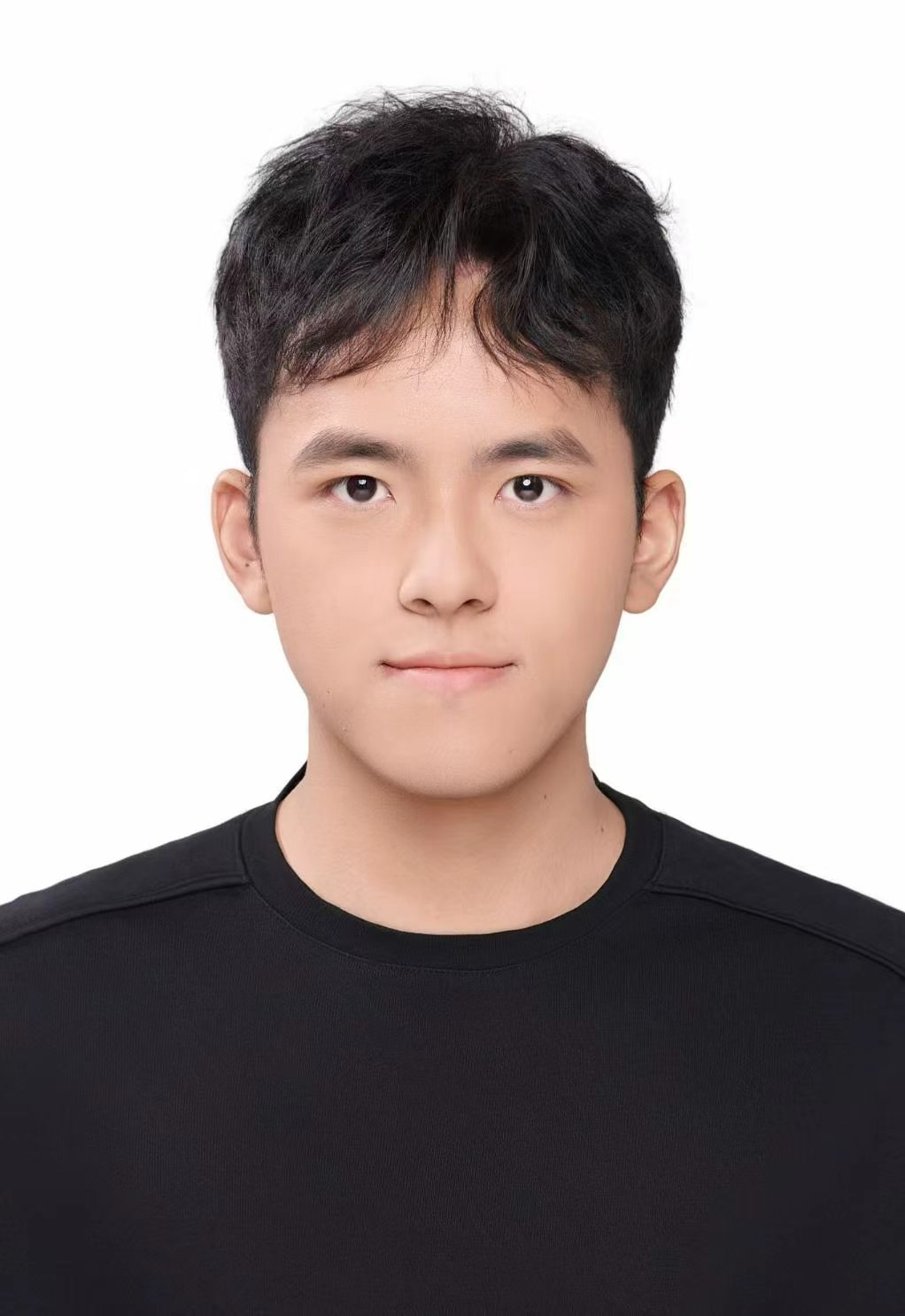}}]{Shiyu Fang}
received the B.S. degree in transportation engineering from Jilin University, Changchun, China. He is currently pursuing the Ph.D. degree with the Department of Traffic Engineering, Tongji University, Shanghai, China, and is a visiting Ph.D. student at Nanyang Technological University, Singapore. His research interests include multi-agent decision-making and coordination, foundation models for autonomous driving, and sim-to-real learning and evaluation for autonomous driving.
\end{IEEEbiography}

\begin{IEEEbiography}[{\includegraphics[width=1in,height=1.25in,clip,keepaspectratio]{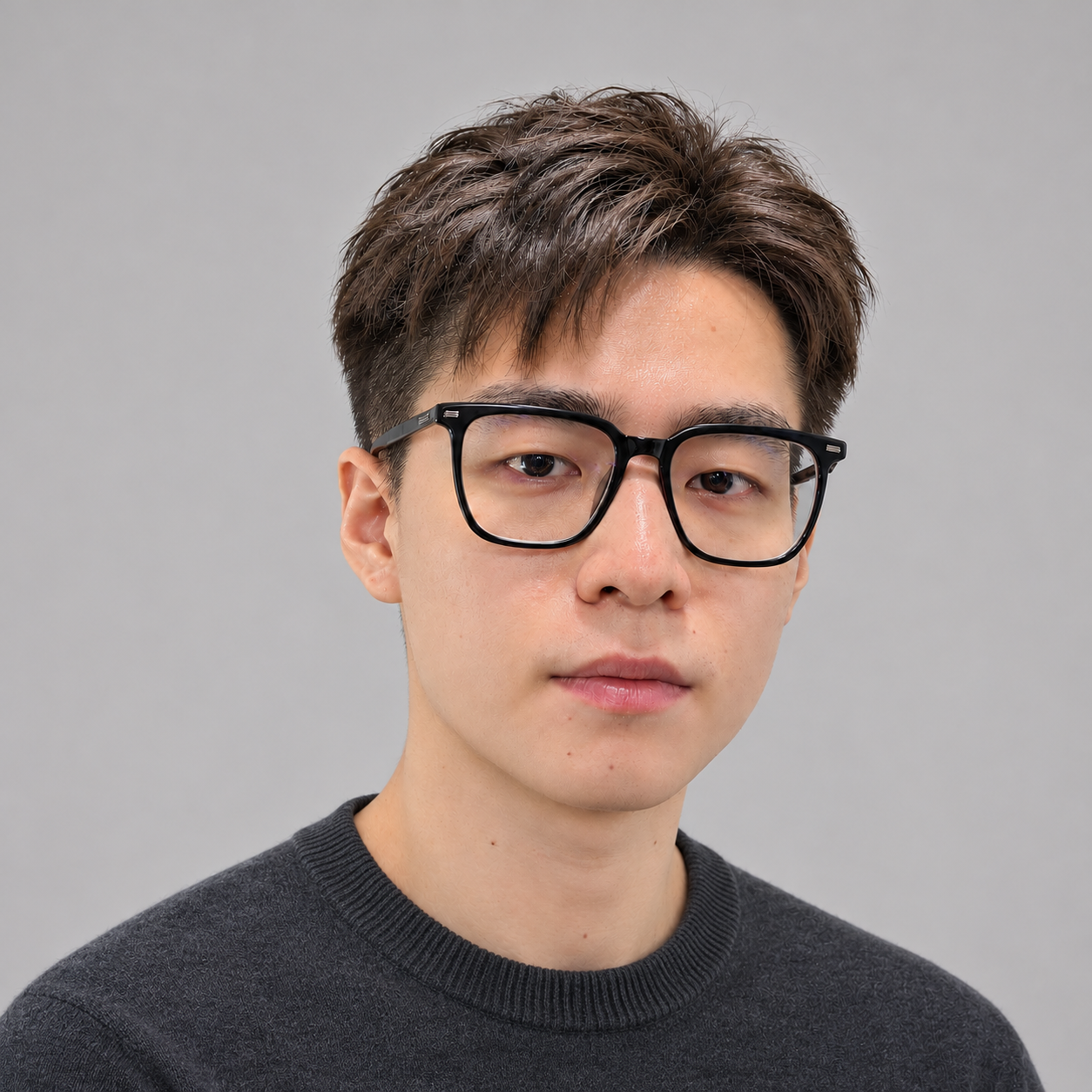}}]{Jiarui Zhang}
received the B.S. degree in College of Civil Aviation from Nanjing University of Aeronautics and Astronautics, Nanjing, China. He is currently pursuing the Ph.D. degree with the Department of Traffic Engineering, Tongji University, Shanghai, China. His main research interests include autonomous driving test and evaluation, and test scenario generation.
\end{IEEEbiography}

\begin{IEEEbiography}[{\includegraphics[width=1in,height=1.25in,clip,keepaspectratio]{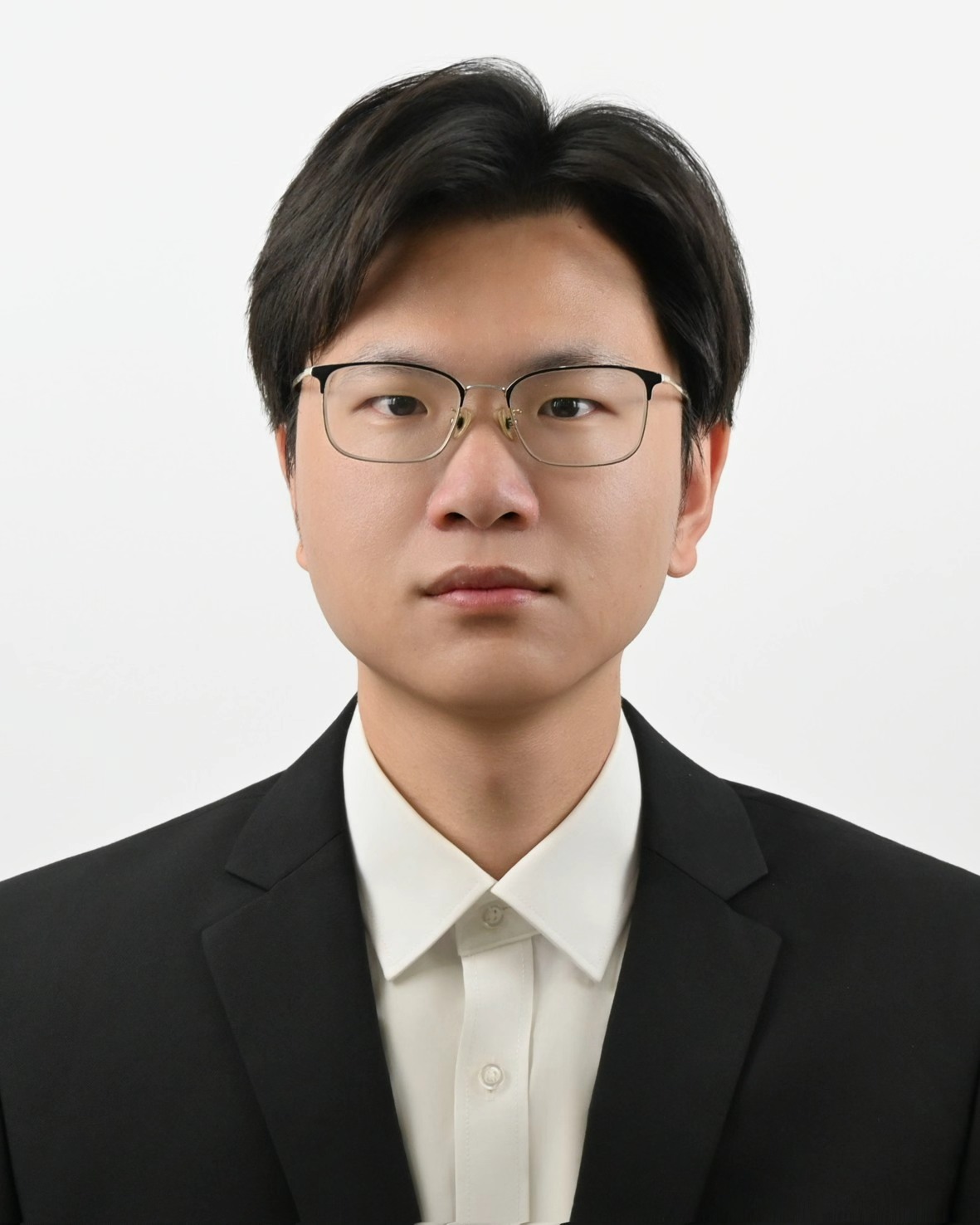}}]{Zhoudong Yan}
received his Bachelor's degree in Vehicle Engineering from Harbin Institute of Technology (Weihai), Shandong, China, and his Master's degree in Vehicle Engineering from Tongji University, Shanghai, China. He is currently pursuing his Ph.D. at the College of Automotive and Energy Engineering, Tongji University. His primary research interests include vehicle braking systems and autonomous driving safety decision-making and control.
\end{IEEEbiography}

\begin{IEEEbiography}[{\includegraphics[width=1in,height=1.25in,clip,keepaspectratio]{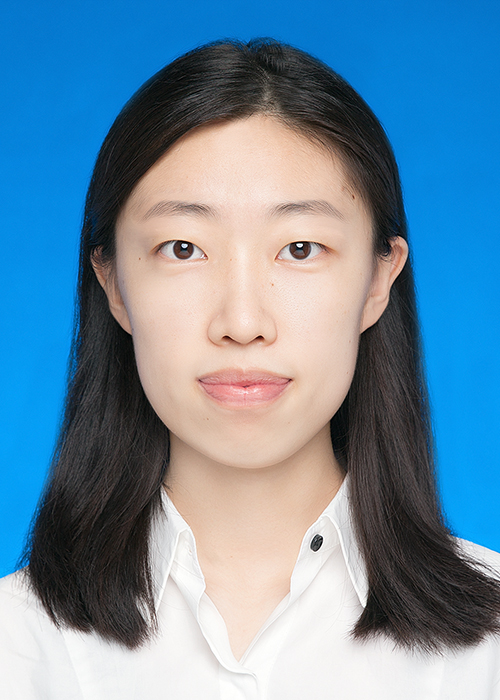}}]{Yiming Cui}
received the B.S. degree in transportation engineering from Tongji University, Shanghai,
China. She is currently pursuing the Ph.D. degree with the Department of Traffic, Tongji University, Shanghai, China. Her main research interests include end-to-end autonomous driving and efficient training methods.
\end{IEEEbiography}

\vfill\newpage
\begin{IEEEbiography}[{\includegraphics[width=1in,height=1.25in,clip,keepaspectratio]{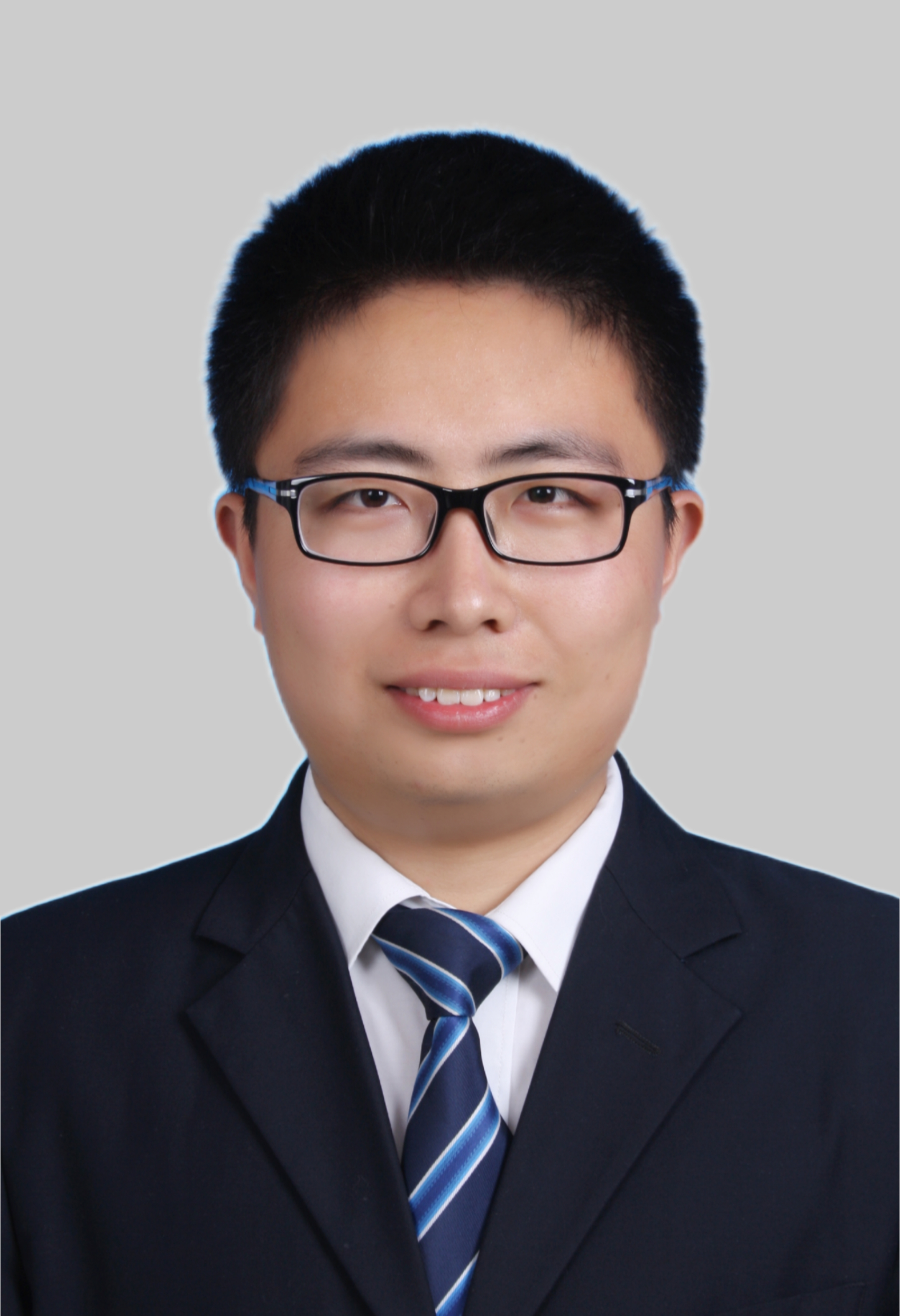}}]{Peng Hang}
is a Research Professor at the Department of Traffic Engineering, Tongji University, Shanghai, China. He received the Ph.D. degree with the School of Automotive Studies, Tongji University, Shanghai, China, in 2019. He was a Visiting Researcher with the Department of Electrical and Computer Engineering, National University of Singapore, Singapore, in 2018. From 2020 to 2022, he served as a Research Fellow with the School of Mechanical and Aerospace Engineering, Nanyang Technological University, Singapore. His research interests include vehicle dynamics and control, decision making, motion planning and motion control for autonomous vehicles. He serves as an Associate Editor of IEEE Transactions on Vehicular Technology, Journal of Field Robotics, IET Smart Cities, and SAE International Journal of Vehicle Dynamics, Stability, and NVH.
\end{IEEEbiography}

\begin{IEEEbiography}[{\includegraphics[width=1in,height=1.25in,clip,keepaspectratio]{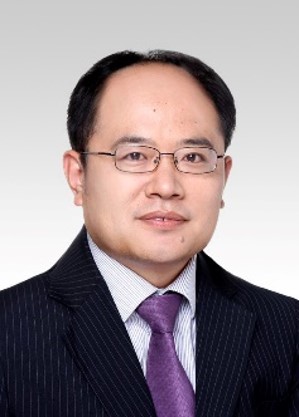}}]{Jian Sun}
received the Ph.D. degree from Tongji University in 2006. Subsequently, he was at Tongji University as a Lecturer, and then promoted to the position as a Professor in 2011, where he is currently a Professor with the College of Transportation Engineering and the Dean of the Department of Traffic Engineering. His main research interests include traffic flow theory, traffic simulation, connected vehicle-infrastructure system, and intelligent transportation systems.
\end{IEEEbiography}

\vfill
\end{document}